\documentclass[a4paper,fleqn]{cas-sc}

\usepackage[numbers, sort&compress]{natbib}

\usepackage[english]{babel}
\usepackage{graphicx,epsfig}
\usepackage{amsmath}
\usepackage{color}
\usepackage{multirow}
\usepackage[normalem]{ulem}
\usepackage{booktabs}
\usepackage{physics}
\usepackage{dsfont}
\usepackage{float}
\usepackage{amsfonts}
\usepackage{eurosym}
\usepackage{lineno}
\usepackage{placeins}
\newcommand{\no}[1]{\textcolor{blue}{\sout{#1}}}

\def\tsc#1{\csdef{#1}{\textsc{\lowercase{#1}}\xspace}}
\tsc{WGM}
\tsc{QE}
\tsc{EP}
\tsc{PMS}
\tsc{BEC}
\tsc{DE}

\begin{document}
\let\WriteBookmarks\relax
\def\floatpagepagefraction{1}
\def\textpagefraction{.001}

\title[mode=title]{Quantum-Inspired Hyperparameter Optimization for Driver Monitoring Models}

\shorttitle{QHPO for Driver Monitoring Models}

\shortauthors{Benítez-Buenache et~al.}

\affiliation[1]{
    organization={GMV},
    department={Department of Artificial Intelligence and Big Data,},
    addressline={Isaac Newton, 11},
    city={Tres Cantos},
    postcode={28760},
    state={Madrid},
    country={Spain}
}

\affiliation[2]{
    organization={Centre de Visió per Computador (CVC)},
    addressline={Campus UAB, Edifici O, s/n},
    city={Cerdanyola del Vallès},
    postcode={08193},
    state={Barcelona},
    country={Spain}
}

\affiliation[3]{
    organization={Rovimática},
    department={R\&D Department,},
    addressline={Avenida de Chinales 26B},
    city={Córdoba},
    postcode={14007},
    state={Andalucía},
    country={Spain}
}

\author[1]{Alexander Benítez-Buenache}[type=editor,
      auid=000,
      bioid=1,
      orcid=0000-0002-2720-7795] 

\author[1]{Aitor Gutiérrez-López}[type=editor,
      auid=000,
      bioid=1,
      orcid=0009-0008-3207-5089]

\author[2]{Laia Domingo-Colomer}[type=editor,
      auid=000,
      bioid=1,
      orcid=0000-0003-3535-3538]

\author[2]{Paula García-Molina}[type=editor,
      auid=000,
      bioid=1,
      orcid=0000-0001-6287-8343]

\author[2]{Oriol Balló-Gimbernat}[type=editor,
      auid=000,
      bioid=1,
      orcid=0009-0000-0134-3206]

\author[3]{Dileep Kumar}[type=editor,
      auid=000,
      bioid=1,
      orcid=0000-0002-6211-1078]

\author[3]{{José Antonio} Sánchez-González}[type=editor,
      auid=000,
      bioid=1,
      orcid=0009-0003-0391-5716]

\author[2]{Fernando Vilariño-Freire}[type=editor,
      auid=000,
      bioid=1,
      orcid=0000-0002-7705-4141]

\author[1]{{Ana María} Sánchez-Montero}[type=editor,
      auid=000,
      bioid=1,
      orcid=0009-0007-0536-7206]

\author[3]{{\'{A}}lvaro Flores-Cueto}[type=editor,
      auid=000,
      bioid=1,
      orcid=0009-0002-0949-7060]

%

\begin{abstract}
Hyperparameter optimization (HPO) is a computationally demanding stage in developing machine-learning models for advanced driver assistance systems. This study investigates a quantum-inspired HPO framework based on tensor train cross approximation, executed entirely on classical hardware. The framework supports heterogeneous hyperparameter domains and integrates direct and quantized tensor train representations with fixed or adaptive rank enrichment. An experimental evaluation examines the influence of these design choices across three settings: precomputed black-box benchmarks, reservoir-based residential energy forecasting, and temporal classification of driver facial activities. The analysis considers predictive performance, best-so-far search trajectories, and variability across optimizer configurations and initializations. Results show that selected tensor-based configurations recover high-performing solutions early, while aggregate performance depends on the task, representation, and rank settings. The forecasting study yields test errors close to those of the classical comparator, and the driver-monitoring study demonstrates integration of the selected classifier into an embedded in-vehicle pipeline. These findings characterize the practical benefits and limitations of tensor train cross approximation HPO and support its further investigation for learning problems with restricted evaluation budgets.
\end{abstract}



\maketitle


\section{Introduction}
\label{sec:intro}

Advanced Driver Assistance Systems (ADAS) combine sensing, perception, and decision-support capabilities to assist drivers and improve vehicle safety. Their development encompasses both the analysis of the driving environment and the assessment of driver and occupant behaviour. The relevance of these capabilities is reflected in vehicle safety assessment programmes and regulatory initiatives, including those associated with Euro NCAP and the National Highway Traffic Safety Administration \cite{fredriksson2021,fodouop2023road}.

Artificial intelligence (AI) supports ADAS through applications such as obstacle detection, road-scene understanding, and in-cabin monitoring \cite{parekh2022review,kumar2025vision,garikapati2024autonomous, mishra2022cabin,tsiktsiris2025}. These applications employ learning models that process images, sensor measurements, or temporal sequences to infer relevant conditions and behaviours. Deep Learning (DL) architectures are particularly relevant to visual perception and temporal analysis. Within Driver Monitoring Systems (DMS), such models support gaze estimation, distraction detection, and drowsiness assessment \cite{merlhiot2022drowsiness,kazum2026}.

The performance of these models depends on hyperparameters that form part of their architecture and training, such as learning rate, batch size, hidden-state dimension, and input sequence length. Unlike model parameters, which are learned during training, hyperparameters are specified as part of the learning procedure. Hyperparameter optimization (HPO) seeks configurations that improve validation performance and support generalization to unseen data \cite{yu2020hyperparameteroptimizationreviewalgorithms, NIPS2011_86e8f7ab}.

Training DL models for ADAS can be computationally demanding, particularly when processing large collections of images or temporal sequences. HPO compounds this cost because evaluating each configuration may require a complete training and validation cycle \cite{Feurer2019,YANG2020295}. Efficient search is therefore important when only a limited number of evaluations/trials is affordable. Classical approaches include grid search, random search \cite{2188385.2188395}, and sequential model-based methods such as Bayesian optimization \cite{10.1007/978-3-642-25566-3_40,7352306}. Their effectiveness depends on the search domain, objective landscape, and available budget, motivating the investigation of complementary optimization strategies.

Quantum computing offers alternative approaches to optimization \cite{abbas2024challenges,baniata2024sok}. However, noisy intermediate-scale quantum (NISQ) devices remain constrained by noise, limited computational resources, and circuit execution requirements \cite{Preskill2018quantumcomputingin}. These limitations motivate interest in quantum-inspired methods that transfer selected mathematical representations or computational principles to classical hardware.

Tensor networks (TNs) provide one such framework by representing high-dimensional objects through connected lower-dimensional tensors. For HPO, the objective over a discretized search domain can be interpreted as a tensor whose entries correspond to hyperparameter configurations. Tensor train (TT) cross approximation constructs a representation from selected entries without exhaustively evaluating the domain \cite{OSELEDETS201070}. Its application to hyperparameter search \cite{sagingalieva2023hybrid} and the use of quantized tensorization \cite{sozykin2022ttopt} motivate the investigation of tensor-based search under restricted evaluation budgets. Their effectiveness nevertheless depends on the structure of the objective and the ranks required to approximate it.

Building on these methods, this work investigates a TT-cross HPO framework supporting heterogeneous hyperparameter domains, direct and quantized TT representations, and fixed or adaptive rank enrichment. The objective is to assess whether these choices recover competitive configurations within limited evaluation budgets and to characterize their behaviour across learning tasks.

The study is framed within the PRISMA project (Intelligent Perception and Response for driving Safety through Adaptive Monitoring). PRISMA investigates an advanced driver-assistance system combining driver monitoring, in-cabin perception, and vehicle information to support risk analysis and context-dependent interaction. Its architecture includes conversational and visual-language components based on Llama 3.1 8B \cite{grattafiori2024llama3} and Qwen2.5-VL-7B \cite{bai2025qwen25vl}, respectively. Within this setting, a temporal facial-activity classifier provides the main application motivating the proposed HPO framework. Optimization is performed offline, before deployment of the selected model in the vehicle.

The contributions of this work are:
\begin{enumerate}
    \item An adaptation of established TT-cross techniques to HPO over heterogeneous candidate sets, integrating direct and quantized representations, adaptive enrichment, and objective-direction control.
    \item An empirical assessment of the practical benefits and limitations of these design choices under constrained evaluation budgets, using precomputed benchmarks and a reservoir-based forecasting task, with the Tree-structured Parzen Estimator (TPE) as the classical baseline.
    \item An application to temporal driver facial-activity classification, complemented by integration of the selected model into an embedded driver-monitoring pipeline.
\end{enumerate}

The remainder of this paper is organized as follows: Section~\ref{sec:related-work} reviews the related work; Section~\ref{sec:methods} describes the methodology; Section~\ref{sec:experiments} presents the benchmark and forecasting experiments and their results; Section~\ref{sec:dmm-application} examines the driver-monitoring application and its embedded integration; and Section~\ref{sec:conclusions} concludes the paper.


\section{Related work}
\label{sec:related-work}

This section briefly reviews classical HPO methods to establish the context for experimental comparison, followed by quantum and quantum-inspired approaches and their relevance to driver monitoring. An exhaustive review of classical HPO is beyond the scope of this study; the methodological focus is the adaptation and evaluation of tensor-network optimization.

\subsection{Classical hyperparameter optimization}
\label{sec:classical-hpo}

Classical HPO methods differ in how they select configurations and allocate evaluation resources \cite{Feurer2019,YANG2020295}. Grid search evaluates a predefined Cartesian product of candidate values, but its cost grows rapidly with the number of variables. Random search samples configurations independently and can allocate evaluations more effectively when only a subset of hyperparameters strongly influences performance \cite{2188385.2188395}.

Sequential model-based optimization uses previous observations to guide subsequent evaluations. Bayesian optimization combines a predictive model with an acquisition criterion to balance exploration and exploitation \cite{10.1007/978-3-642-25566-3_40,7352306}. The Tree-structured Parzen Estimator (TPE) models the distributions of configurations associated with better and worse objective values, using their density ratio to guide candidate selection \cite{NIPS2011_86e8f7ab}. Its support for mixed and conditional domains makes it a relevant comparator for the search spaces considered here.

Complementary methods reduce evaluation cost through adaptive resource allocation. Hyperband combines successive-halving schedules with different initial resource allocations, progressively retaining promising configurations \cite{li2018hyperbandnovelbanditbasedapproach}. Asynchronous Successive Halving (ASHA) extends this strategy to parallel execution without requiring workers to synchronize at each stage \cite{li2020massivelyparallelhyperparametertuning}. These methods primarily determine how much training a configuration receives, whereas methods such as TPE guide which configurations are proposed; the two mechanisms can therefore be combined.

\subsection{Quantum and quantum-inspired hyperparameter optimization (QHPO)}
\label{sec:QHPO}

Quantum approaches to HPO include algorithms requiring quantum hardware and quantum-inspired methods executed on classical computers. The former encompass quantum annealing and gate-based computation, while the latter transfer selected mathematical representations or search principles to classical optimization.

\subsubsection{Quantum algorithms}

Quantum annealing (QA) is related to adiabatic quantum computation, whose foundations include the adiabatic theorem and its computational formulation \cite{born1928beweis,doi:10.1137/080734479,RevModPhys.90.015002}. Annealing-based optimization seeks low-energy configurations of a programmed objective \cite{FINNILA1994343,PhysRevE.58.5355,Yarkoni_2022}. Its connection to combinatorial optimization is commonly expressed through Ising and quadratic unconstrained binary optimization (QUBO) formulations \cite{Barahona_1982,cipra2000ising, kochenberger2014unconstrained,10.3389/fphy.2014.00005}.

Applying QA to HPO requires representing the learning objective, or an appropriate approximation, in a compatible form. This is challenging for black-box objectives over mixed domains, since encoding and auxiliary-variable requirements can substantially increase the problem size \cite{10.1007/978-3-031-57870-0_30}. Hybrid workflows instead use annealers for structured subproblems. For example, quantum-assisted support vector regression has been investigated for learning-curve prediction and early termination of unpromising training runs \cite{Amboage2024, wulff2023hyperparameteroptimizationquantumassistedmodel, wulff2024distributed}. These studies report computational savings under their experimental settings, but practical scalability remains dependent on the surrogate formulation and available hardware.

Gate-based quantum computing supports algorithms with theoretical advantages for specific computational problems \cite{doi:10.1137/S0097539795293172,PhysRevLett.103.150502}; these results do not directly establish an advantage for HPO. Under noisy intermediate-scale quantum (NISQ) conditions \cite{Preskill2018quantumcomputingin}, variational quantum algorithms combine parameterized quantum circuits with classical optimization \cite{cerezo2021variational}. Representative examples include the variational quantum eigensolver \cite{peruzzo2014variational,TILLY20221} and the quantum approximate optimization algorithm \cite{farhi2014quantumapproximateoptimizationalgorithm}.

For HPO, parameterized circuits have been investigated as surrogate models fitted to previously evaluated configurations \cite{consulpacareu2023}. Their representational capacity depends, among other factors, on data encoding \cite{PhysRevA.103.032430}. Reported benefits relative to grid or random search do not necessarily extend to stronger model-based comparators \cite{consulpacareu2023}. Moreover, barren plateaus can impede optimization \cite{mcclean2018barren,larocca2025barren}, while circuit architecture and optimizer settings introduce additional tuning requirements \cite{10821353}. Trainability must also be considered alongside the possibility of efficient classical simulation \cite{cerezo2025does}.

Other proposals investigate Grover-based search and quantum walks for global optimization or neural-network training \cite{grover1996fast,doi:10.1137/040605072,jura2025,8923910}. Their relevance to practical HPO depends on the objective-access model, circuit requirements, and total evaluation cost. Consequently, advantages established for an idealized search procedure should be distinguished from improvements in an end-to-end learning workflow.

\subsubsection{Tensor network approaches to HPO}

Tensor networks (TNs) provide the quantum-inspired framework adopted in this work. They represent high-order tensors through connected lower-dimensional cores and are extensively used in quantum many-body physics \cite{orus2019tensor,biamonte2020, RevModPhys.82.277,PhysRevLett.91.147902}. Architectures include tensor train (TT), also known as a matrix product state (MPS), projected entangled pair states, and multiscale entanglement renormalization networks \cite{doi:10.1137/090752286,verstraete2004,PhysRevLett.99.220405}. Their computational efficiency depends on the ranks required to represent the target object.

In TN-based HPO, a discretized objective landscape is represented as a tensor whose entries correspond to hyperparameter configurations. TT-cross constructs an approximation from selected entries without evaluating the complete tensor \cite{OSELEDETS201070}. TTOpt \cite{sozykin2022ttopt} and TetraOpt \cite{app15041852} use TT-cross and maximum-volume (MaxVol) selection to explore objective landscapes. The MaxVol principle identifies index subsets supporting the approximation through their linear-algebraic structure \cite{goreinov2010find}.

Related methods employ different optimization mechanisms. PROTES learns a probabilistic TT representation for sampling candidate solutions \cite{batsheva2023protes}, while Optima-TT addresses optimization of functions represented in TT format \cite{chertkov2022}. TN-based optimization has also been investigated in robotics, electronic-package design, and global optimization \cite{doi:10.1177/02783649231217527, 9762916,10.1021/acs.jctc.1c00292}.

Applications to learning models report favorable results relative to grid search \cite{sagingalieva2023hybrid} and competitive performance against random search and Bayesian optimization on neural architecture search benchmarks \cite{app15041852}. These findings motivate further evaluation, but their scope depends on the tasks, domains, and budgets considered. Relevant limitations include discretization of continuous variables, sensitivity to tensor rank and ordering, and the availability of exploitable low-rank structure.

Beyond TNs, quantum-inspired HPO has also been explored through metaheuristic search, including quantum search-enhanced bat algorithm (QS-BAT) \cite{VINOTHA2026200431}. 

\subsection{Driver monitoring and drowsiness detection}
\label{sec:DD}

Driver drowsiness detection is an important application of in-cabin monitoring. Yawning is frequently considered a behavioural indicator of drowsiness \cite{GigantiEtAl2010,CatliEtAl2015,KassemEtAl2020}, although its detection alone does not establish the driver's drowsiness level. Approaches include  facial-image classification, geometric criteria, and temporal modelling. Facial landmarks provide compact, non-invasive features describing eye and mouth movements, making them relevant to embedded monitoring systems.

Florez et al.~\cite{FlorezEtAl2024} combined Convolutional Neural Network (CNN) based eye-state classification with a Mouth Aspect Ratio (MAR) threshold, generating an alert when both indicated drowsiness. Using the Night-Time Yawning Microsleep Eyeblink Driver Distraction (NITYMED) dataset~\cite{PetrellisEtAl2021}, they reported 96.55\% accuracy and a response time of 33~ms on a Jetson Nano. Kumar et al.~\cite{KumarEtAl2025} investigated AlexNet-based yawning detection using frontal facial images from Yawning Detection Dataset (YawDD) ~\cite{abtahi2014yawdd}, reporting an AUC of 0.94.

For temporal classification, Rahmawati et al.~\cite{RahmawatiEtAl2025} evaluated One-dimensional CNN (1DCNN), Long Short-Term Memory (LSTM), and bidirectional LSTM (BiLSTM) models using Eye Aspect Ratio (EAR), MAR, and head-rotation features from YawDD. They also constructed a separate evaluation dataset, reporting 99\% accuracy with BiLSTM for binary yawning versus non-yawning classification. This task differs from multiclass recognition, which must distinguish yawning from other facial activities, such as talking.

Zambrano et al.~\cite{ZambranoEtAl2026} addressed fatigue, distraction, and emotion recognition using EAR, MAR, gaze, and head pose, training on two public datasets and evaluating on a private dataset. Yawning detection used a MAR threshold, while MobileNetV2 identified other driver conditions. Reported accuracies were 100\% for distraction, 85.19\% for yawning, 88.89\% for eye state, 100\% for happiness, and 96.3\% for anger. These results provide application-specific context, although differences in tasks, datasets, and evaluation protocols prevent direct comparison across studies.

Together, these studies illustrate the relevance of facial-image analysis and landmark-based temporal models to driver monitoring, including implementation on embedded platforms. For temporal classifiers, architectural and training hyperparameters introduce an additional design problem, particularly when each configuration requires costly training. This motivates the present study of TT-cross-based HPO for a three-class facial-activity classifier, focusing on the predictive performance attained and its evolution over successive model evaluations.


\section{Methodology} \label{sec:methods}

We develop a quantum-inspired hyperparameter optimization algorithm based on the TT-cross approach used in TetraOpt \cite{sagingalieva2023hybrid}. The implementation extends the reference formulation to heterogeneous search domains and incorporates quantized tensorization, adaptive rank enrichment, and objective-direction control. It is worth noting that, as this is a quantum-inspired algorithm, the entire computational implementation is carried out on classical hardware.

\subsection{TT-cross-based hyperparameter optimization}
\label{sec:tt_cross_hpo}

Let $\boldsymbol{\lambda}=(\lambda_1,\ldots,\lambda_d)$ denote a configuration of $d$ hyperparameters. Each hyperparameter $\lambda_k$ takes values from a finite candidate set $\Lambda_k=\{v_{k,0},\ldots,v_{k,n_k-1}\}$, where $n_k=|\Lambda_k|$ is the number of candidates and $v_{k,i_k}$ denotes the candidate at index $i_k$. The search domain is $\Lambda=\Lambda_1\times\cdots\times\Lambda_d$. Numerical variables are discretized using linear or logarithmic grids, while categorical and binary variables are represented by their admissible choices.

The objective function $f(\boldsymbol{\lambda})$ is the performance metric obtained by training the model with hyperparameter configuration $\boldsymbol{\lambda}$ and evaluating it on the validation set. Depending on the task, the objective is to maximize a predictive score, such as classification accuracy or F1-score, or to minimize an error measure, such as mean absolute error (MAE) or mean squared error (MSE). Over the discrete search domain, the objective function is represented by a tensor $\mathcal{A}$,
\begin{equation}
    \mathcal{A}(i_1,\ldots,i_d)
    =
    f(v_{1,i_1},\ldots,v_{d,i_d}),
    \qquad
    i_k\in\{0,\ldots,n_k-1\}.
    \label{eq:objective_tensor}
\end{equation}
Rather than evaluating all $\prod_{k=1}^{d} n_k$ configurations, the method constructs a TT approximation,
\begin{equation}
    \widehat{\mathcal{A}}(i_1,\ldots,i_d)
    =
    G_1(i_1)\cdots G_d(i_d),
    \label{eq:tt_approximation}
\end{equation}
where $\widehat{\mathcal{A}}$ approximates the objective tensor $\mathcal{A}$, and $G_k\in\mathbb{R}^{r_{k-1}\times n_k\times r_k}$ is the $k$-th TT core. Fixing its candidate index $i_k$ gives the matrix slice $G_k(i_k)\in\mathbb{R}^{r_{k-1}\times r_k}$. The internal dimensions $r_k$, for $k=1,\ldots,d-1$, are the TT ranks and control the representation capacity. The boundary ranks $r_0=r_d=1$ ensure that the matrix product yields a scalar approximating the objective value for each hyperparameter configuration.

TT-cross constructs this approximation from selected tensor entries \cite{OSELEDETS201070}, using MaxVol to identify informative index subsets during successive sweeps \cite{goreinov2010find}. Each requested entry corresponds to evaluating a hyperparameter configuration, and the best observed configuration is retained throughout the search. The procedure requires only objective values and is therefore independent of the learning model and its training algorithm.

Unlike the common discretization cardinality used in the reference formulation \cite{sagingalieva2023hybrid}, our implementation allows a different $n_k$ for each hyperparameter. This accommodates, for example, a two-choice variable alongside a finely discretized numerical variable. The modification extends the reference implementation; heterogeneous mode sizes are already supported by the general TT formalism.

\subsection{Direct and quantized representations}
\label{sec:improvements}

We consider two representations. QHPO-TT assigns one tensor mode to each hyperparameter. QHPO-QTT incorporates quantized tensor train (QTT) tensorization following TTOpt \cite{sozykin2022ttopt}. For a mode with $n_k=2^{m_k}$ candidates, the index is decomposed as
\begin{equation}
    i_k=\sum_{\ell=0}^{m_k-1}2^\ell b_{k,\ell},
    \qquad b_{k,\ell}\in\{0,1\},
    \label{eq:qtt_encoding}
\end{equation}
replacing the original mode with $m_k$ binary modes.

QTT requires tensor-mode sizes that are powers of two. When a hyperparameter candidate-set cardinality does not satisfy this condition, either the direct TT representation can be used or its index domain can be padded to the next power of two. In the latter case, additional indices are mapped to the last valid candidate, preserving the original set of admissible values while introducing redundant representations. Quantization can reduce representation costs and support finer grids when the resulting tensor admits moderate ranks. However, it also changes the approximation structure.

\subsection{Rank selection and adaptive enrichment}
\label{sec:adaptive_rank}

The TT ranks $r_k$ determine the internal dimensions connecting adjacent cores and control the representation capacity. The initial rank setting $r$ specifies their initialization, subject to the dimensional constraints of the tensor, while the boundary ranks remain $r_0=r_d=1$. Higher ranks allow more expressive approximations but generally increase storage and computational requirements and can affect the number of objective evaluations requested during the search. Fixed-rank operation is compared with adaptive enrichment based on rectangular maximum-volume selection \cite{MIKHALEV2018187}.

Using a column-selection convention, the adaptive procedure adds at most one column per iteration of the index-selection process. This permits gradual enrichment of the approximation rather than imposing a uniform rank increment after every complete sweep. In the fixed-rank variant, the basic MaxVol procedure is used without enrichment.

The experiments examine the trade-off between representation capacity and evaluation cost. Neither higher initial ranks nor adaptive enrichment is assumed to improve performance uniformly across tasks.

\subsection{Objective function transformation}
\label{sec:objective_transformation}

To accommodate both maximization and minimization, the validation metric is mapped to a positive, bounded score \cite{sozykin2022ttopt}:
\begin{equation}
    s(\boldsymbol{\lambda})=
    \begin{cases}
        \displaystyle \frac{\pi}{2}
        -\arctan\!\left(f(\boldsymbol{\lambda})\right),
        & \text{minimization},\\[6pt]
        \displaystyle \frac{\pi}{2}
        +\arctan\!\left(f(\boldsymbol{\lambda})\right),
        & \text{maximization}.
    \end{cases}
    \label{eq:objective_transformation}
\end{equation}

This transformation maps the objective values to $(0,\pi)$, with larger scores corresponding to better configurations for both minimization and maximization, thereby guiding the MaxVol-based exploration toward the desired extrema.

The TT-cross-based procedure approximates the tensor of transformed scores, while the original metric is retained for reporting and selecting the best observed configuration. Although the transformation preserves the relevant ordering, its nonlinearity can affect the tensor approximation and index selection. It is therefore part of the numerical specification of the method.

Thus, the resulting algorithm combines established tensor methods within an adapted HPO procedure. 

\subsection{Tensor train initialization}
\label{sec:tensor-initialization}

The cross approximation procedure starts from an initial tensor train representation, whose cores are subsequently updated using sampled objective values. Initialization can influence the index subsets selected during the first sweeps and, consequently, the subsequent search trajectory. 

Preliminary tests motivated different initialization scales for the direct and quantized representations. For QHPO-TT, the cores are initialized with random entries between 0 and 1. For QHPO-QTT, they are initialized with small-magnitude entries of $\epsilon=10^{-6}$. This distinction accounts for the different tensor structures: QTT distributes each hyperparameter index across multiple binary modes, resulting in a longer chain of cores whose contractions can be sensitive to the initialization scale.

\section{Experimental results} \label{sec:experiments}

\subsection{Precomputed black-box benchmark}
\label{sec:precomputed-benchmark}

\subsubsection{Problem description}\label{sec:precomputed-description}

The first experiment uses the precomputed black-box problems provided by HPOBench \cite{eggensperger2022}\footnote{https://pypi.org/project/simple-hpo-bench/}. For each dataset $D$, the benchmark defines a finite hyperparameter domain $\Lambda_D$ and an accuracy function $f_D(\boldsymbol{\lambda})$. Accuracy values are retrieved by querying the benchmark without retraining the underlying model, enabling extensive testing. The optimizers have access only to explicitly queried objective values; the complete set of precomputed objective values is not used to guide the search. Therefore, the hyperparameter optimization is described as
\begin{equation}
    \boldsymbol{\lambda}_D^{*}
    \in
    \operatorname*{arg\,max}_{\boldsymbol{\lambda}\in\Lambda_D}
    f_D(\boldsymbol{\lambda}).
    \label{eq:benchmark-objective}
\end{equation}

The experiments consider the following datasets: \texttt{australian}, \texttt{blood\_transfusion}, \texttt{credit\_g}, \texttt{kc1}, \texttt{phoneme}, and \texttt{segment}. The \texttt{car} and \texttt{vehicle} datasets were excluded because preliminary runs frequently achieved an accuracy of 1.0 at the first trials, leaving limited scope for assessing subsequent search improvements. All selected datasets share the discrete domain summarized in Table \ref{tab:hpo-search-spaces}, containing $10\times10\times3\times10\times10=30\,000$ configurations.

\begin{table}[!htb]
\centering
\caption{Shared discrete search domain for the selected benchmark
datasets. Intervals indicate the minimum and maximum candidate
values, rather than continuous sampling domains; $n_k$ denotes
the number of values.}
\label{tab:hpo-search-spaces}
\small
\setlength{\tabcolsep}{5pt}
\renewcommand{\arraystretch}{1.08}
\begin{tabular}{@{}lcr@{}}
\toprule
\textbf{Hyperparameter}
& \textbf{Candidate range}
& \textbf{$n_k$} \\
\midrule
\texttt{alpha}
& $[10^{-8},1]$ & 10 \\
\texttt{batch\_size}
& $[4,256]$ & 10 \\
\texttt{depth}
& $\{1,2,3\}$ & 3 \\
\texttt{learning\_rate\_init}
& $[10^{-5},1]$ & 10 \\
\texttt{width}
& $[16,1024]$ & 10 \\
\midrule
\multicolumn{2}{l}{Total configurations}
& $30\,000$ \\
\bottomrule
\end{tabular}
\end{table}

TPE \cite{NIPS2011_86e8f7ab} is compared with QHPO-TT and QHPO-QTT. For each TT-cross-based method, we evaluate initial ranks $r\in\{1,2,3,5,7,10\}$ with fixed-rank operation and adaptive enrichment, giving twelve settings per representation. To examine the diversity of the results in terms of mean and standard deviation, each setting is evaluated through $20$ runs with different optimizer initializations. TPE is also evaluated through $20$ runs.

QHPO-TT operates on the original tensor domain. For QHPO-QTT, each mode of cardinality $n_k$ is extended to $\widetilde n_k = 2^{\lceil\log_2 n_k\rceil}$. A decoded index $\widetilde i_k$ is mapped to the original candidate set through $i_k=\min(\widetilde i_k,n_k-1)$. Thus, padded indices refer to existing candidates rather than introducing new hyperparameter values. For this benchmark, the padded shape is $(16,16,4,16,16)$, represented by eighteen binary modes. The QTT is initialized directly in this binary representation, without constructing the full objective tensor.

Each run allows up to 200 trials. QHPO caches evaluated configurations, so repeated requests reuse stored values without consuming additional trials. It also stops when cumulative cache hits exceed 20 times the number of completed evaluations. This repetition-based criterion does not establish global convergence and is not applied to TPE.

Performance is assessed through the final best accuracy and the evaluation at which it is first attained. For each dataset and method, the run with the highest final best accuracy is selected to illustrate its best-so-far trajectory, considering all evaluated settings for QHPO. Ties are resolved by the higher mean best-so-far accuracy over 200 evaluations. Further ties are resolved by lower initial rank and then lower adaptive enrichment. These selected trajectories represent favorable observed runs rather than typical performance.

A complementary analysis reports the mean and standard deviation of final best accuracy and the best trial across all runs and settings. For QHPO, the resulting dispersion therefore reflects both initialization variability and sensitivity to optimizer settings. Earlier attainment of a method's own best value is interpreted descriptively, as it does not imply fewer evaluations to reach a common accuracy target.

All runs are recorded using Optuna \cite{optuna_2019}, which stores each trial's hyperparameter configuration and objective value.

\begin{figure}[pos={!htbp}]
    \centering
    \includegraphics[
        width=\columnwidth
    ]{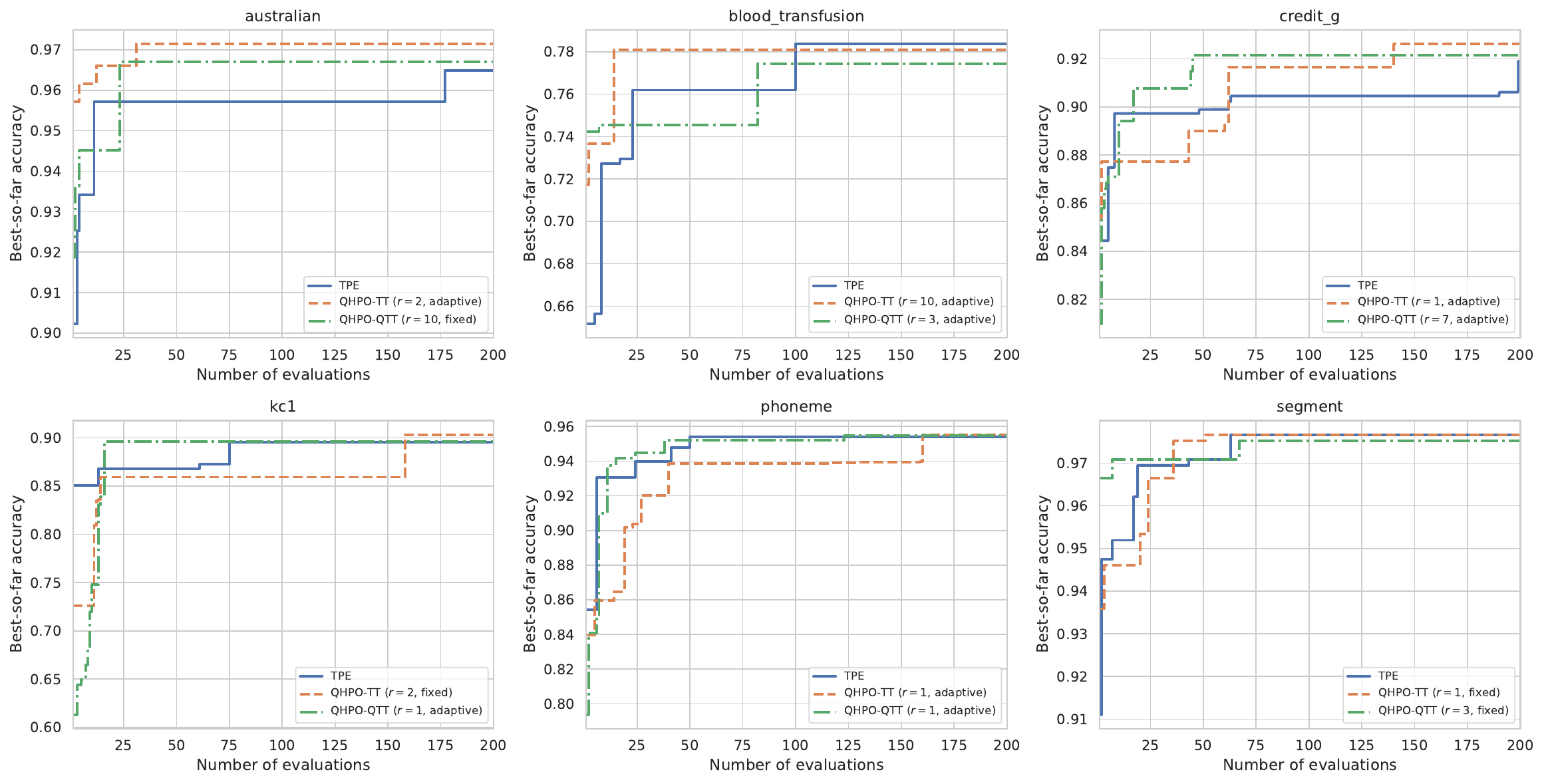}
    \caption{
        Best-so-far accuracy across the precomputed benchmark datasets. For each dataset and method, the individual run with the highest final accuracy is shown. Ties are resolved by higher mean best-so-far accuracy over 200 trials, followed by earlier attainment of the final best value. Further ties favor lower initial rank and lower adaptive enrichment. For QHPO, selection spans all evaluated ranks and enrichment settings; the selected setting is indicated in each legend.
    }
    \label{fig:best-evolution-all-datasets}
\end{figure}

\subsubsection{Results}\label{sec:results-black-box}

This experiment characterizes the predictive quality and search behaviour of the evaluated methods in a controlled setting, where precomputed objective values allow repeated comparisons without retraining the underlying models. This enables an assessment of how effectively each method explores the discrete hyperparameter domain, considering both the final accuracy attained and the availability of competitive configurations during the search. The latter is particularly relevant to applications in which each objective evaluation requires costly model training.

Figure~\ref{fig:best-evolution-all-datasets} shows that selected QHPO configurations can match or exceed the final accuracy of the displayed TPE executions. On \texttt{australian}, QHPO-TT rapidly identifies a configuration with higher accuracy than TPE and retains this advantage throughout the search. On \texttt{credit\_g}, QHPO-QTT achieves strong early improvements, while QHPO-TT subsequently obtains the highest final accuracy. On \texttt{kc1}, QHPO-QTT approaches its final value early, whereas QHPO-TT improves later and ultimately surpasses the displayed TPE result. These examples illustrate the ability of suitable tensor configurations to recover high-performing solutions within the available budget.

Favorable early search behaviour is also observed on the remaining datasets. On \texttt{blood\_transfusion}, QHPO-TT attains most of its improvement early, although TPE eventually reaches a slightly higher accuracy. On \texttt{segment}, QHPO-TT approaches the final accuracy attained by TPE with fewer evaluations. On \texttt{phoneme}, the selected QHPO-QTT execution reaches high accuracy during the initial part of the search. The different trajectories indicate that the relative benefits of direct and quantized representations depend on the dataset.

\begin{figure}[pos={!htbp}]
    \centering
    \includegraphics[
        width=\textwidth
    ]{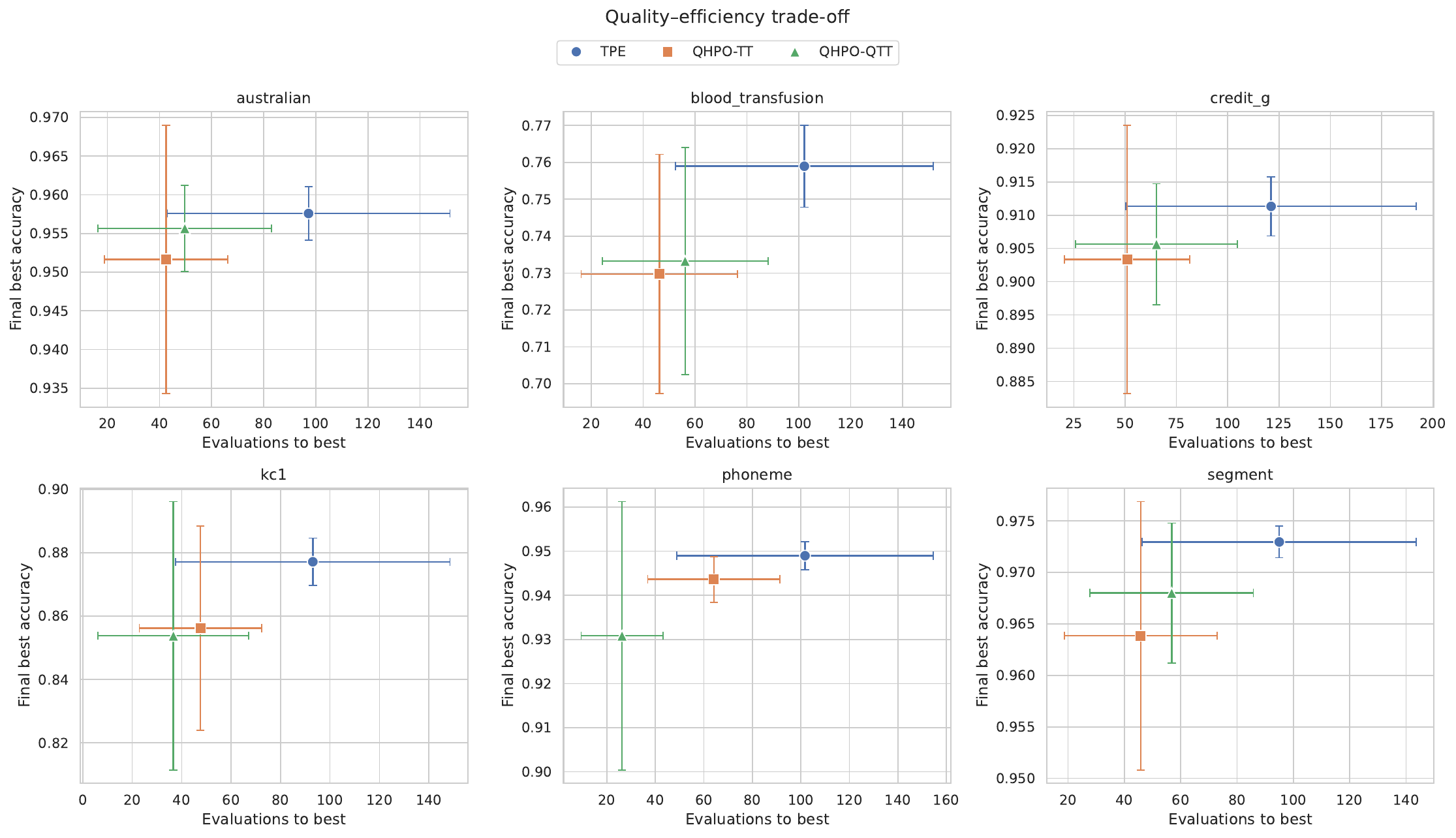}
    \caption{
        Quality--efficiency trade-off for TPE, QHPO-TT, and
        QHPO-QTT across the benchmark datasets. Each point represents
        the mean final best accuracy and the mean number of evaluations
        required to identify the best configuration, while the
        horizontal and vertical error bars indicate one standard
        deviation across runs. Points closer to the upper-left region
        are preferable, as they combine higher predictive accuracy
        with fewer black-box evaluations.
    }
    \label{fig:quality-efficiency-all-datasets}
\end{figure}

Figure~\ref{fig:quality-efficiency-all-datasets} places these selected outcomes in the context of the aggregated results. The tensor-based methods generally attain their own final best values at earlier evaluation indices, while TPE achieves the highest mean final accuracy on all six datasets. The distinction matters: earlier attainment of a method's own best value does not necessarily imply fewer evaluations to reach the same accuracy as another method. Furthermore, the QHPO summaries pool different rank and enrichment settings, so their dispersion reflects both sensitivity to these settings and variability among initializations.

\begin{figure*}[pos={!htbp}]
    \centering
    \includegraphics[width=0.8\textwidth]{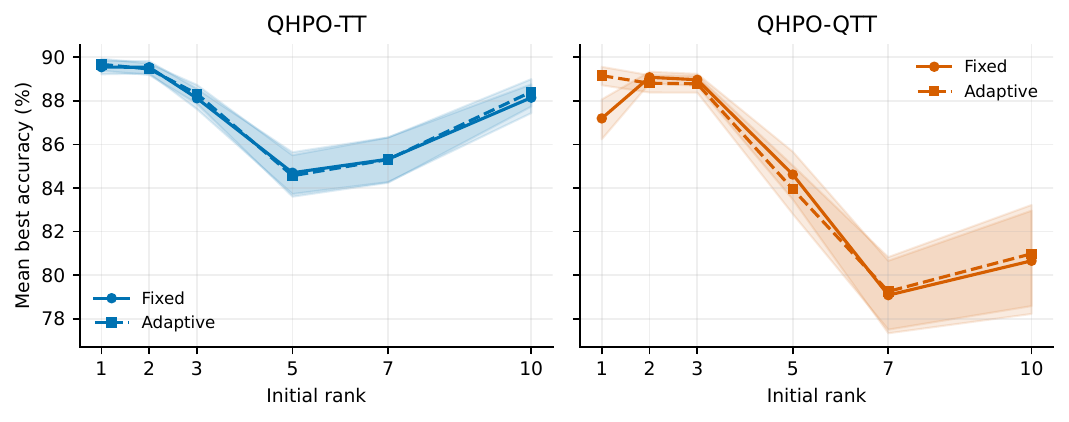}
    \caption{Effect of initial rank and fixed or adaptive rank enrichment
    on mean best accuracy for QHPO-TT (left) and QHPO-QTT (right)
    across the precomputed benchmark datasets.}
    \label{fig:rank-configuration}
\end{figure*}

To further examine the sensitivity to optimizer settings reflected in these aggregated results, Figure~\ref{fig:rank-configuration} shows the influence of initial rank and adaptive enrichment on mean best accuracy. For QHPO-TT, ranks 1 and 2 achieve the highest values, with closely aligned fixed and adaptive results across the evaluated ranks. For QHPO-QTT, adaptive enrichment improves the result at initial rank 1, while ranks 2 and 3 provide similarly high accuracy under both strategies. Higher initial ranks offer no consistent improvement and generally yield lower accuracy, particularly for QHPO-QTT. These observations support initial ranks between 1 and 3 as a practical starting range for the considered benchmark.

Taken together, the results identify early availability of competitive configurations as a potential practical benefit of TT-cross HPO. This is particularly relevant when each evaluation involves costly model training and the application can accept a small difference in final accuracy in exchange for a shorter search. The observed benefit remains task- and configuration-dependent. Selected QHPO executions provide favorable accuracy trajectories, while the pooled results emphasize the importance of optimizer configuration. However, quantifying the associated computational savings requires measuring the evaluations and training time needed to obtain an application-relevant target accuracy.

\subsection{Reservoir computing for residential energy forecasting}
\label{sec:reservoirs}

\subsubsection{Problem description}

To evaluate the algorithm on a realistic, non-synthetic problem, the hyperparameters of a reservoir computing (RC) model are optimized for residential energy-demand forecasting. Complementing the experiments in Section~\ref{sec:precomputed-benchmark}, this experiment tests whether the implemented TT-cross-based method transfers effectively to a real-world industrial time-series problem and whether the design choices introduced in Section~\ref{sec:methods} remain effective relative to a standard HPO baseline. RC is a recurrent learning framework for temporal data in which the input drives a high-dimensional dynamical state generated by a fixed, randomly initialized recurrent network \cite{jaegerTheechoStateapproachAnalysing2001, tanakaRecentAdvancesPhysical2019}. Because the recurrent dynamics are not trained, learning is restricted to fitting a linear readout, typically through ridge regression. This makes RC computationally efficient and well suited to settings with limited data. Despite its simple training procedure, RC has achieved strong performance in time-series forecasting and can accurately reproduce the dynamics of chaotic systems from observations \cite{pathakUsingMachineLearning2017, domingoOptimalQuantumReservoir2022}. Next-generation reservoir computing (NG-RC) is also considered, in which the randomly initialized recurrent network is replaced by a deterministic feature map constructed from time-delayed inputs and their polynomial combinations \cite{gauthierNextGenerationReservoir2021}. RC provides a suitable benchmark for hyperparameter optimization for two main reasons. First, because the recurrent dynamics are fixed, model performance is strongly determined by the hyperparameters defining the reservoir and readout. RC therefore provides a sensitive testbed for comparing hyperparameter optimizers. Second, fitting the readout requires only a linear regression, allowing many model configurations to be evaluated at a reasonable computational cost.

The experiment uses the EMSIG residential energy-forecasting benchmark \cite{bruckeBenchmarkingReservoirComputing2024}. The dataset contains energy measurements recorded by decentralized household energy-management systems in the DACH region at a resolution of $15$ minutes. The selected data correspond to the EMS 3 unit, representing one building in the dataset, and cover the period from January 1, 2019 to December 31, 2020. The target is the total active power consumption. The time series is normalized using a \texttt{StandardScaler} fitted exclusively on the training partition. It is then divided chronologically into training, validation, and test sets containing 70\%, 15\%, and 15\% of the data, respectively. The forecasting task is autoregressive, using past demand to predict demand $H = 4$ time steps, or 60 minutes, into the future. This horizon reduces the influence of the strong short-lag autocorrelation present at the original $15$-minute resolution. Performance is evaluated using the mean absolute error (MAE) on the validation set, which serves as the optimization objective.

\begin{table}[!htbp]
\centering
\caption{Hyperparameters optimized in the reservoir computing study. The parameter \texttt{model\_type} selects the model family, while \texttt{alpha} applies to both classical RC and NG-RC. The remaining hyperparameters are conditional on the selected family.}
\label{tab:rc-hyperparams}
\begin{tabular}{@{}llp{7.2cm}@{}}
\toprule
\textbf{Hyperparameter} & \textbf{Type} & \textbf{Meaning} \\
\midrule
\texttt{model\_type} & boolean & Model family
(classical RC / NG-RC). \\
\texttt{alpha} & float (log scale) & Ridge-regression regularization strength. \\
\midrule
\multicolumn{3}{@{}l}{\textit{Classical RC}} \\
\texttt{N} & int & Number of reservoir nodes. \\
\texttt{a} & float & Leak rate. \\
\texttt{W\_rad} & float & Spectral radius. \\
\texttt{use\_delay\_embed} & boolean & Whether to add daily delay taps to the input. \\
\midrule
\multicolumn{3}{@{}l}{\textit{Next-generation RC}} \\
\texttt{N} & int & Maximum feature budget. \\
\texttt{n\_lags} & int & Number of past observations in the feature window. \\
\texttt{stride} & int & Spacing between consecutive lagged observations. \\
\texttt{include\_quad} & boolean & Whether to include quadratic interaction features ($p=2$) or only linear features ($p=1$). \\
\bottomrule
\end{tabular}
\end{table}

Rather than selecting a model family in advance, the classical RC and NG-RC variants are optimized jointly within a single study. The optimizer selects the family through a categorical hyperparameter. This setting tests the algorithm on a conditional, mixed-type search space because several hyperparameters are active only for one of the two model families. The optimized hyperparameters are summarized in Table~\ref{tab:rc-hyperparams}. The categorical parameter \texttt{model\_type} selects between classical RC and NG-RC, while \texttt{alpha}, which controls the ridge-regression regularization strength, applies to both families. The remaining hyperparameters are family-specific. For classical RC, they determine the reservoir size and dynamical memory through the leak rate, spectral radius, and optional daily delay embedding. For NG-RC, they determine the polynomial feature construction through the feature budget, lag-window length, stride, and inclusion of quadratic interaction terms.

In this experiment, the three design factors introduced in Section~\ref{sec:methods} are varied to characterize their effects on a real-world forecasting task. The evaluated settings combine initial TT ranks in $\{1,2,3,5\}$, fixed or adaptive rank operation, and direct TT or QTT encoding. This produces $4 \times 2 \times 2 = 16$ QHPO configurations, together with one classical optimization baseline. Again, TPE \cite{TPE} serves as the classical baseline, given its support for the conditional, mixed-type search space associated with the two model families. All optimization studies are implemented and tracked using Optuna, with each assigned the same budget of $200$ trials.

\subsubsection{Results}\label{sec:results-reservoirs}

\begin{figure}[pos={!htbp}]
    \centering
    \includegraphics[width=0.5\linewidth]{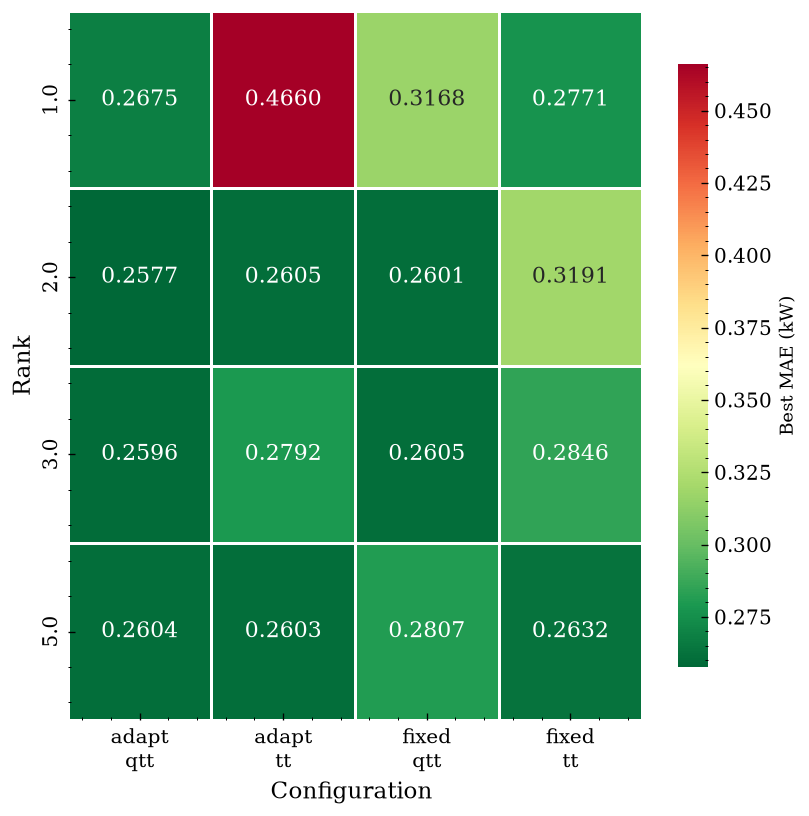}
    \caption{Best validation mean absolute error (MAE) obtained for each
    TT-cross configuration. Rows indicate the initial TT rank, while columns
    correspond to combinations of fixed or adaptive rank and TT or QTT
    encoding. Lower values indicate better forecasting performance.}
    \label{fig:rc-heatmap}
\end{figure}

The analysis first examines how the three QHPO design factors (initial rank, adaptive enrichment, and QTT encoding) affect the quality of the recovered solution. Figure~\ref{fig:rc-heatmap} reports the best validation Mean Absolute Error (MAE) for each of the sixteen configurations. Three patterns stand out. Rank governs stability at the low end: at rank~1, the vanilla adaptive-TT configuration collapses to an MAE of $0.466$~kW, far worse than any other configuration, whereas ranks~2 and~3 give the strongest and most consistent results. Increasing the rank to~5 brings no further gain and slightly degrades several configurations, indicating that a modest rank already captures the low-order structure of this landscape. The QTT encoding is the most consistent stabilizer: the QTT columns are uniformly strong across ranks, and QTT is what rescues the rank-1 corner ($0.268$~kW with adaptive QTT versus $0.466$~kW with adaptive vanilla TT). The best validation configuration is rank~2 with adaptive rank and QTT ($0.258$~kW). Overall, the landscape is forgiving: outside two unstable corners, most configurations concentrate within a narrow $0.26$--$0.28$~kW band, so the choice of rank and encoding affects robustness more than the best attainable value.

To compare the most competitive configurations against the classical baseline, the selected models are retrained and evaluated on the test split, which is not used during optimization. Table~\ref{tab:test_benchmark} reports validation MAE, test MAE, and the number of trials each study needed to reach its best value. Notably, the absolute test MAEs are lower than the validation MAEs for every method, including the fixed baseline ($0.222$ vs.\ $0.322$~kW): the test period is intrinsically easier to forecast than the validation period, so only within-split rankings are meaningful, not the difference between a method's validation and test scores.

\begin{table}[pos=!hbp]
\centering
\caption{Validation and test performance of the baseline and selected
hyperparameter optimization configurations on the EMSIG dataset. The final
column reports the trial at which the best validation value was first observed.}
\label{tab:test_benchmark}
\begin{tabular}{lccc}
\toprule
Method & Val.\ MAE (kW) & Test MAE (kW) & Best trial \\
\midrule
Baseline & 0.322 & 0.222 & -- \\
TPE & 0.262 & 0.207 & 200 \\
QHPO ($r=2$, adaptive, QTT) & \textbf{0.258} & 0.201 & 196 \\
QHPO ($r=3$, adaptive, QTT) & 0.260 & 0.208 & 83 \\
QHPO ($r=2$, fixed, QTT) & 0.260 & \textbf{0.200} & 58 \\
QHPO ($r=5$, adaptive, TT) & 0.261 & 0.204 & 195 \\
QHPO ($r=5$, adaptive, QTT) & 0.260 & 0.205 & 65 \\
QHPO ($r=2$, adaptive, TT) & 0.261 & 0.204 & 20 \\
\bottomrule
\end{tabular}
\end{table}

\begin{figure*}[pos={!htbp}]
    \centering
    \includegraphics[width=\textwidth]{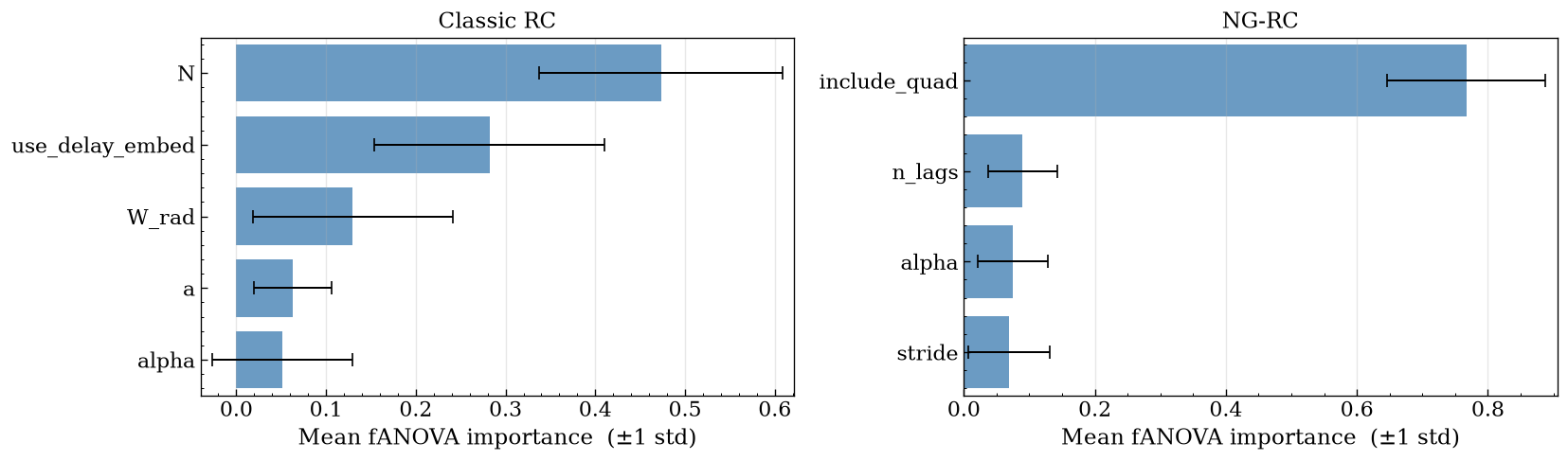}
    \caption{Mean fANOVA hyperparameter importance for classical RC and NG-RC.
    The analysis is performed separately for the best instance of each model family. Bars show the mean importance, and error bars indicate one standard deviation across the analyzed optimization studies.}
    \label{fig:rc-param-importance}
\end{figure*}

On the test split, the TT-cross optimizer performs on par with the classical TPE baseline. Every evaluated configuration improves on the persistence baseline, and the QHPO configurations bracket TPE's test MAE of $0.207$~kW from both sides: the best validation result is obtained by the adaptive-rank QTT configuration at rank~2 ($0.258$~kW), with several further QHPO configurations at or slightly below TPE. The differences among the top methods are small, on the order of a few thousandths of a kW, and the ordering is not preserved between splits: the configuration that was best on validation (rank~2, adaptive, QTT) is only mid-ranked on test ($0.201$~kW). This reshuffling is expected, as the hyperparameter optimization is targeting the minimization of the validation MAE, and thus has no information about the model's generalization capacity. More importantly, the best QHPO method slightly outperforms the TPE algorithm on the validation set, which is the target of the hyperparameter optimizer, while minimizing the number of configurations it needs to test.

Finally, the optimizer's search yields interpretable structure about the task itself. Figure~\ref{fig:rc-param-importance} shows the fANOVA hyperparameter importances computed separately for the two model families. For classic RC, the reservoir size $N$ and the daily delay-embedding flag \texttt{use\_delay\_embed} dominate, with the spectral radius \texttt{W\_rad} third, confirming that reservoir capacity and access to daily-periodic context are the decisive factors at the one-hour horizon. For NG-RC, a single factor dominates: the inclusion of quadratic interaction features (\texttt{include\_quad}) accounts for the bulk of the performance variance, while the lag-window parameters (\texttt{n\_lags}, \texttt{stride}) and the readout regularization \texttt{alpha} contribute comparatively little. In both families, a small number of hyperparameters drive most of the variance, which is precisely the low-effective-dimensionality regime in which the TN surrogate is expected to be efficient, and is consistent with the small number of trials needed to reach competitive solutions.

\section{Application to a driver monitoring model} \label{sec:dmm-application}

Following the previous experiments, the proposed optimization framework is applied to a driver-monitoring model. Training this model requires more time per evaluation, limiting the feasibility of repeating the extensive exploration of optimizer settings conducted in the preceding experiments. The application study therefore focuses on selected QHPO configurations, informed by preliminary tests and the findings of the previous experiments, to examine their behaviour in a setting with more costly objective evaluations.

\subsection{Driver monitoring model} \label{sec:driver-monitoring}

\begin{figure}[pos={!htbp}]
    \centering
    \includegraphics[
        width=\textwidth
    ]{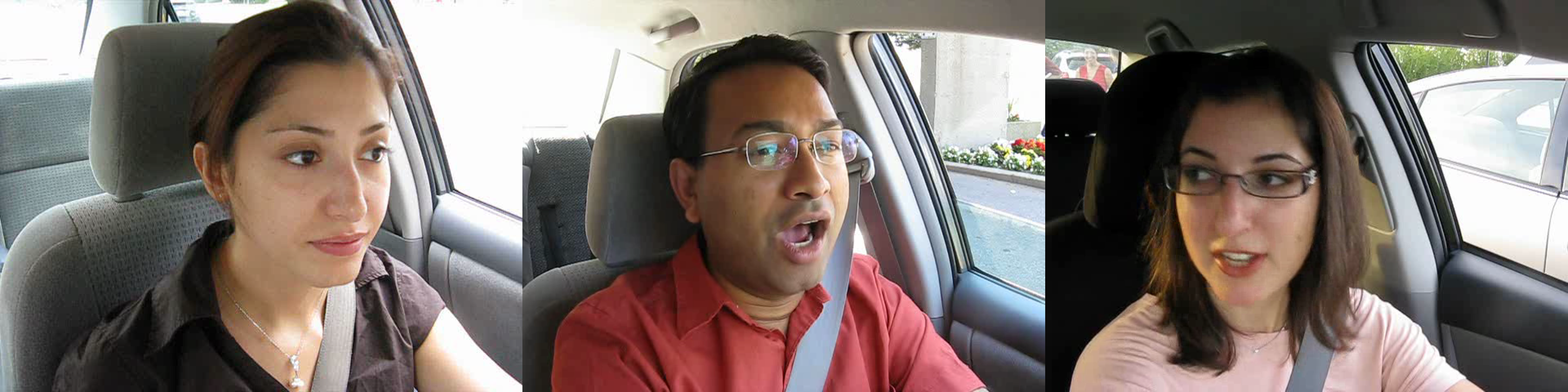}
    \caption{
        Example frames from the YawDD dataset used in the driver facial-activity classification experiment.
    }
    \label{fig:yawdd-sample-images}
\end{figure}

The application addresses temporal classification of driver facial activities into three categories: Normal (Silent), Talking, and Yawning. It uses the public YawDD dataset \cite{abtahi2014yawdd}, which contains in-cabin video recordings of participants exhibiting these behaviours at 30 frames per second. A task-specific subset is constructed by extracting frames, filtering those unrelated to the target activities, and assigning the corresponding class labels. The data are partitioned at video level into training and validation subsets. For each hyperparameter configuration, the model is trained on the training subset, and its classification accuracy on the validation subset serves as the HPO objective. The validation subset is therefore used throughout optimization and model selection. Figure~\ref{fig:yawdd-sample-images} shows representative frames from the dataset illustrating the facial activities considered in this experiment.

Facial landmarks are extracted using a pretrained PIPNet model \cite{JLS21}. The classifier input is derived from the distance between landmarks 62 and 66, corresponding to the inner upper and lower lip positions. Coordinate differences are normalized by the detected face bounding-box dimensions to reduce the influence of changes in image scale.

For frame $t$, the mouth-opening feature is
\begin{equation}
    d_t =
    100\sqrt{
        \left(
            \frac{x_{66,t}-x_{62,t}}{w_{\mathrm{bbox},t}}
        \right)^2
        +
        \left(
            \frac{y_{66,t}-y_{62,t}}{h_{\mathrm{bbox},t}}
        \right)^2
    },
    \label{eq:mouth_opening}
\end{equation}
where $(x_{j,t},y_{j,t})$ denotes the coordinates of landmark
$j$, and $w_{\mathrm{bbox},t}$ and $h_{\mathrm{bbox},t}$
are the face bounding-box width and height. Consecutive
measurements form a sequence
$X=(d_1,\ldots,d_T)^{\mathsf T}\in\mathbb{R}^{T\times1}$,
capturing the temporal evolution of mouth opening.

\begin{table}[pos=!hbp]
\centering 
\caption{Architecture of the temporal LSTM classifier for normal, talking, and yawning activities. The input consists of sequences of normalized mouth-opening measurements. Sequence length, hidden-state dimension, and activation function are selected through hyperparameter optimization.} \label{tab:lstm_architecture} 
\begin{tabular}{lll} 
\hline 
\textbf{Layer} & \textbf{Configuration} & \textbf{Output Shape} \\
\hline 
Input & Sequence length = \texttt{seq\_len}, feature dimension = 1 & $(\texttt{seq\_len},1)$ \\
LSTM & 2 layers, hidden size = \texttt{hidden}, dropout = 0.2 & $(\texttt{seq\_len},\texttt{hidden})$ \\
Activation & \texttt{activations} $\in$ \{ReLU, GELU\} & $(\texttt{hidden})$ \\
Fully Connected & Linear$(\texttt{hidden},3)$ & $(3)$ \\
\hline 
\end{tabular} \end{table}

The classifier uses a LSTM model
\cite{hochreiter1997long}. As summarized in
Table~\ref{tab:lstm_architecture}, two stacked LSTM layers
process the input sequence, with dropout set to 0.2.
The final hidden representation is passed through either
ReLU or GELU and a fully connected layer producing three
class scores. Sequence length, hidden-state dimension,
and activation function are selected through HPO.

\subsection{Hyperparameter optimization process} \label{sec:results-driver-monitoring}

The HPO process compares QHPO-TT with fixed rank 2, fixed-rank and adaptive QHPO-QTT with initial rank 2, and TPE with continuous and discrete search-space formulations. 

\begin{table}[pos=!hbp]
\centering
\caption{Optimized hyperparameters for the temporal LSTM driver-monitoring classifier, including candidate ranges and cardinalities. Learning-rate candidates are logarithmically spaced; integer-valued candidates are linearly spaced.}
\label{tab:dm-hyperparams}
\small
\setlength{\tabcolsep}{4pt}
\renewcommand{\arraystretch}{1.12}
\begin{tabular}{@{}llp{4.5cm}cr@{}}
\toprule
\textbf{Hyperparameter}
& \textbf{Type}
& \textbf{Meaning}
& \textbf{Range / choices}
& \textbf{Candidates} \\
\midrule
\texttt{lr}
& float
& Learning rate
& $[10^{-4},10^{-1}]$
& 32 \\
\texttt{batch}
& int
& Training batch size
& $[16,128]$
& 16 \\
\texttt{hidden}
& int
& LSTM hidden-state dimension
& $[8,128]$
& 16 \\

\texttt{seq\_len}
& int
& Number of input time steps
& $[30,210]$
& 32 \\

\texttt{activations}
& enum
& Activation function
& $\{\mathrm{GELU},\mathrm{ReLU}\}$
& 2 \\
\midrule
\multicolumn{4}{l}{\textbf{Total configurations}}
& $\mathbf{524\,288}$ \\
\bottomrule
\end{tabular}
\end{table}

The QHPO configurations share the discrete domain summarized in Table~\ref{tab:dm-hyperparams}. It includes learning rate, training batch size, hidden-state dimension, input sequence length, and activation function, yielding $524\,288$ candidate configurations. All candidate-set cardinalities are powers of two, so the QTT representation requires no padding. Classification accuracy on the validation subset is maximized as the optimization objective. All methods use a maximum budget of 125 new model evaluations (trials) and the same cache-based stopping criterion. Previously evaluated configurations are retrieved from the cache without retraining the model or consuming an additional trial. The search terminates when the budget is exhausted or the cumulative number of cache hits exceeds twenty times the number of new objective evaluations. This repetition-based criterion explains the different lengths of the reported trajectories; it does not certify convergence to a global optimum.

\begin{figure}[pos=!hbp]
    \centering
    \includegraphics[
        width=0.8\columnwidth
    ]{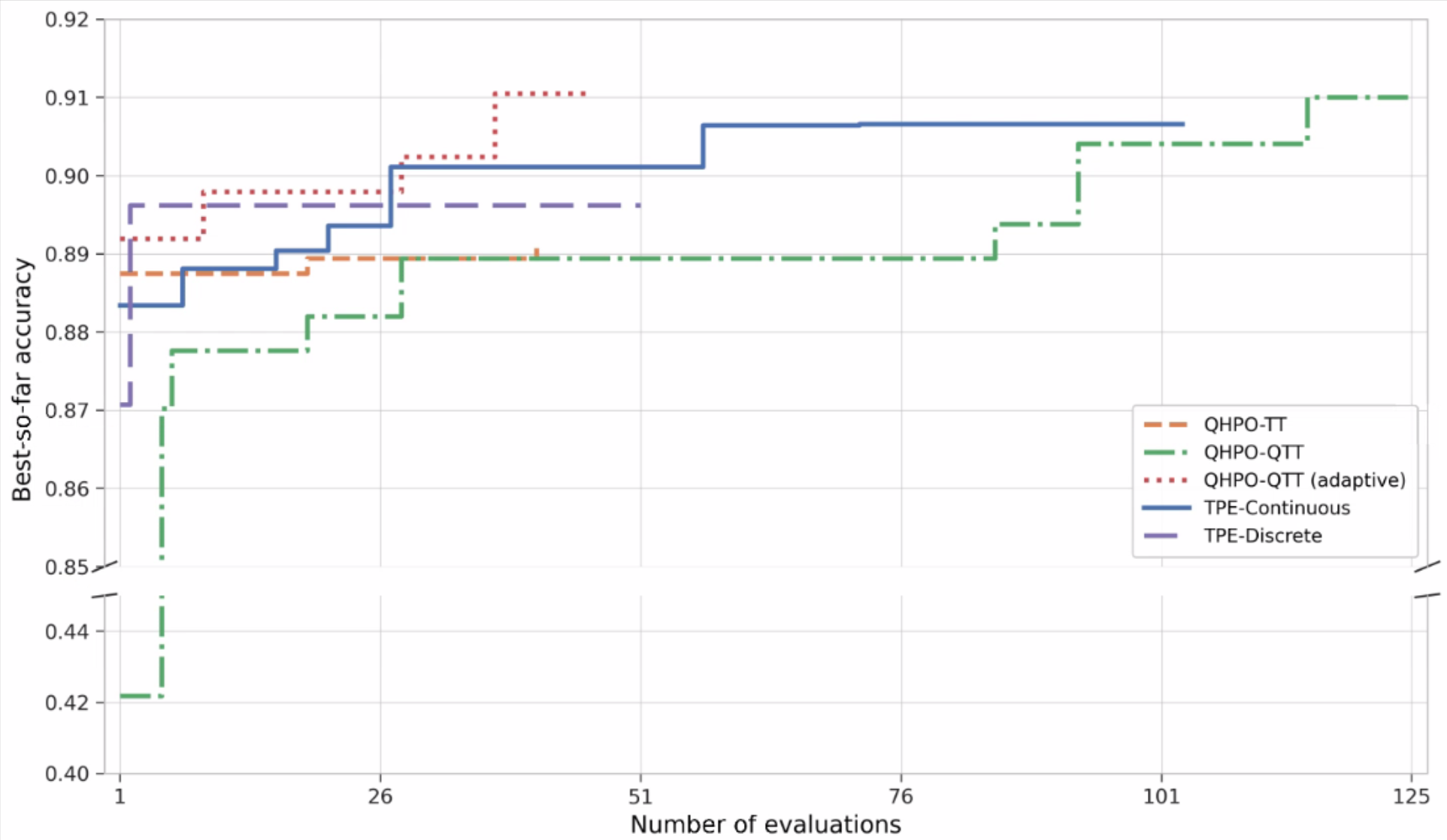}
    \caption{
        Best-so-far validation accuracy as a function of the number of trials for TPE (continuous and discrete), QHPO-TT, and QHPO-QTT (fixed and adaptive).
    }
    \label{fig:result-driver-monitoring}
\end{figure}

Figure~\ref{fig:result-driver-monitoring} presents the best-so-far validation accuracy of the evaluated configurations. Adaptive QHPO-QTT reaches an accuracy of approximately 0.91 earlier than its fixed-rank counterpart. Fixed-rank QHPO-QTT approaches the same final accuracy after a longer search. Both achieve higher final displayed values than the TPE executions and the direct TT configuration. For these executions, adaptive enrichment therefore provides a favorable trajectory by identifying a high-performing configuration within relatively few model evaluations.

The discrete categorical TPE formulation repeatedly revisits previously evaluated configurations, triggering the cache-based stopping criterion relatively early. Its shorter trajectory therefore reflects limited generation of new configurations under the selected settings, rather than exhaustion of the search domain. 

These observations illustrate the potential of selected QHPO configurations to identify high-accuracy solutions early in a computationally demanding application. Their scope is the reported optimization histories: the curves do not establish robustness across initializations, and the validation accuracies are used for configuration selection rather than independent assessment of predictive generalization.

\subsection{In-cabin integration}
The classifier configured with the hyperparameters selected by adaptive QHPO-QTT was integrated into the vehicle's driver-monitoring pipeline, which combines face detection and tracking, facial landmark localization, head-pose estimation, and driver-state analysis. The model was exported to ONNX and executed through TensorRT in FP16 on a Jetson AGX Orin 64 GB platform running JetPack 6.0. The implementation used C++ and CUDA, with FFmpeg supporting camera acquisition.

\begin{figure}[pos={!htbp}]
    \centering
    \includegraphics[
        width=0.8\columnwidth
    ]{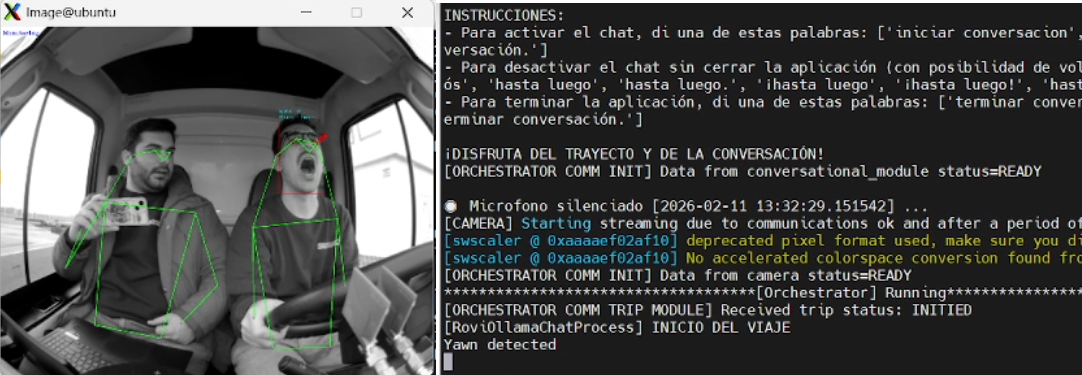}
    \caption{
        In-vehicle demonstration of the embedded driver-monitoring pipeline, showing facial landmark localization and the detection of a yawning event from the in-cabin camera.
    }
    \label{fig:yawning-detected}
\end{figure}

Figure~\ref{fig:yawning-detected} illustrates a yawning detection obtained using the in-cabin camera. This demonstration establishes the functional integration of the selected classifier within the embedded pipeline. It complements the offline optimization study by demonstrating operation in the target environment.

\section{Conclusions} \label{sec:conclusions}

This work investigated a quantum-inspired hyperparameter optimization framework based on TT cross approximation, executed entirely on classical hardware. By supporting heterogeneous candidate sets, direct and quantized TT representations, and adaptive rank enrichment, the framework provides a flexible approach to exploring hyperparameter domains. Its evaluation across precomputed benchmarks, residential energy forecasting, and driver facial-activity classification demonstrated its applicability to different learning tasks.

The experiments identified QHPO configurations that recover predictive performance close to that of classical optimization and, in selected executions, exceed the final accuracy obtained by TPE. Several trajectories also showed favorable early search behaviour, making competitive configurations available before the evaluation budget was exhausted. The aggregated benchmark results favored TPE in mean final accuracy, while competitive TT-cross configurations achieved similar observed test errors in forecasting. Together, these findings support a task-dependent use of TT-cross HPO and highlight representation and rank selection as consequential design choices.

The driver-monitoring application illustrates the practical relevance of this approach. Adaptive QHPO-QTT reached a validation accuracy of approximately 0.91 earlier than its fixed-rank counterpart in the displayed executions. The classifier configured with its selected hyperparameters was subsequently integrated into an embedded in-vehicle pipeline, demonstrating a complete path from offline hyperparameter search to functional deployment of an ADAS component.

Early access to an adequately performing configuration is particularly valuable when model training dominates the cost of optimization. The observed search trajectories therefore motivate the use of QHPO in settings where evaluation budgets are constrained and useful predictive performance must be obtained with limited training effort. Further assessment using common accuracy targets and measured optimization time will establish the extent of the resulting computational benefit. 

Future methodological work will investigate the adaptation of Density-Matrix Renormalization Group (DMRG) techniques to the adaptive tensor approximation process \cite{garcíamolina2026seemps}. In particular, DMRG-inspired two-core updates and truncation strategies will be explored as mechanisms for adjusting TT ranks during the search. Their evaluation will examine whether more flexible rank adaptation improves the balance between approximation capacity, objective evaluations, and computational cost. These developments, together with broader application studies, offer a concrete route toward strengthening TT-cross-based HPO for computationally demanding activities.

\section*{Acknowledgments}

This work was carried out within the PRISMA project (\textit{Percepción y Respuesta Inteligente para la Seguridad en la conducción mediante Monitorización Adaptativa}), funded by CDTI Innovación with the support of the Spanish Ministry of Science, Innovation and Universities under the Misiones Ciencia e Innovación 2024 programme.

The authors thank the other members of the PRISMA consortium for their contributions to hardware, software, and algorithm development throughout the project. These developments provided supporting capabilities that indirectly contributed to the deployment and integration of the driver-monitoring solution within the vehicle cabin.

\section*{Author contribution statement}
All authors developed the idea and the theory. 

\section*{Competing financial interest statement}
The authors declare to have no competing financial and non-financial interests.



\bibliographystyle{cas-model2-names}

\bibliography{bibliography}

@article{parekh2022review,
  title={A review on autonomous vehicles: Progress, methods and challenges},
  author={Parekh, Darsh and Poddar, Nishi and Rajpurkar, Aakash and Chahal, Manisha and Kumar, Neeraj and Joshi, Gyanendra Prasad and Cho, Woong},
  journal={Electronics},
  volume={11},
  number={14},
  pages={2162},
  year={2022},
  publisher={MDPI}
}

@article{kumar2025vision,
  title={Vision technologies in autonomous vehicles: progress, methodologies, and key challenges},
  author={Kumar, Hemant and Mamoria, Pushpa and Dewangan, Deepak Kumar},
  journal={International Journal of System Assurance Engineering and Management},
  volume={16},
  number={12},
  pages={4035--4068},
  year={2025},
  publisher={Springer}
}

@article{garikapati2024autonomous,
  title={Autonomous vehicles: Evolution of artificial intelligence and the current industry landscape},
  author={Garikapati, Divya and Shetiya, Sneha Sudhir},
  journal={Big Data and Cognitive Computing},
  volume={8},
  number={4},
  pages={42},
  year={2024},
  publisher={MDPI}
}

@article{mishra2022cabin,
  title={In-cabin monitoring system for autonomous vehicles},
  author={Mishra, Ashutosh and Lee, Sangho and Kim, Dohyun and Kim, Shiho},
  journal={Sensors},
  volume={22},
  number={12},
  pages={4360},
  year={2022},
  publisher={MDPI}
}

@article{tsiktsiris2025,
  title={A complete in-cabin monitoring framework for autonomous vehicles in public transportation},
  author={Tsiktsiris, Dimitris and Lalas, Antonios and Dasygenis, Minas and Votis, Konstantinos},
  journal={IET Intelligent Transport Systems},
  volume={19},
  number={1},
  pages={e12612},
  year={2025},
  publisher={Wiley Online Library}
}

@article{merlhiot2022drowsiness,
  title={How drowsiness and distraction can interfere with take-over performance: A systematic and meta-analysis review},
  author={Merlhiot, Ga{\"e}tan and Bueno, Mercedes},
  journal={Accident Analysis \& Prevention},
  volume={170},
  pages={106536},
  year={2022},
  publisher={Elsevier}
}

@article{kazum2026,
  title={Next-Generation Driver Monitoring Systems: A Review of Multimodal Detection of Distraction, Drowsiness, and Sudden Medical Conditions},
  author={Kazum, Hasan A and Al-Bakry, Abbas Mohsin and Waleed, Jumana},
  journal={Statistics, Optimization \& Information Computing},
  volume={15},
  number={6},
  pages={4553--4576},
  year={2026}
}

@article{fredriksson2021,
  title={European NCAP program developments to address driver distraction, drowsiness and sudden sickness},
  author={Fredriksson, Rikard and Lenn{\'e}, Michael G and van Montfort, Sjef and Grover, Colin},
  journal={Frontiers in neuroergonomics},
  volume={2},
  pages={786674},
  year={2021},
  publisher={Frontiers Media SA}
}

@article{fodouop2023road,
  title={The Road to Optimal Safety: Crash-Adaptive Regulation of Autonomous Vehicles at the National Highway Traffic Safety Administration},
  author={Fodouop, Kevin MK},
  journal={NYUL Rev.},
  volume={98},
  pages={1358},
  year={2023},
  publisher={HeinOnline}
}

@incollection{GigantiEtAl2010,
  author    = {Giganti, Fiorenza and Zilli, Ilaria and
               Aboudan, Simona and Salzarulo, Piero},
  title     = {Sleep, Sleepiness and Yawning},
  booktitle = {The Mystery of Yawning in Physiology and Disease},
  editor    = {Walusinski, Olivier},
  series    = {Frontiers of Neurology and Neuroscience},
  volume    = {28},
  pages     = {42--46},
  publisher = {Karger},
  address   = {Basel, Switzerland},
  year      = {2010},
  doi       = {10.1159/000307078},
  url       = {https://doi.org/10.1159/000307078}
}

@article{CatliEtAl2015,
  author  = {Catli, Tolgahan and Acar, Mustafa and Hanci, Deniz and
             Arikan, Osman Kursat and Cingi, Cemal},
  title   = {Importance of Yawning in the Evaluation of Excessive
             Daytime Sleepiness: A Prospective Clinical Study},
  journal = {European Archives of Oto-Rhino-Laryngology},
  volume  = {272},
  pages   = {3611--3615},
  year    = {2015},
  doi     = {10.1007/s00405-014-3302-1},
  url     = {https://doi.org/10.1007/s00405-014-3302-1}
}

@inproceedings{KassemEtAl2020,
  author    = {Kassem, Haider A. and Chowdhury, Morshed U. and
               Abawajy, Jemal and Al-Sudani, Ahmed Raad},
  title     = {Yawn Based Driver Fatigue Level Prediction},
  booktitle = {Proceedings of the 35th International Conference on
               Computers and Their Applications},
  editor    = {Lee, Gordon and Jin, Ying},
  series    = {EPiC Series in Computing},
  volume    = {69},
  pages     = {372--382},
  publisher = {EasyChair},
  year      = {2020},
  doi       = {10.29007/67kk},
  url       = {https://doi.org/10.29007/67kk},
  issn      = {2398-7340}
}

@article{FlorezEtAl2024,
  author  = {Florez, Ruben and Palomino-Quispe, Facundo and
             Alvarez, Ana Beatriz and Coaquira-Castillo, Roger Jesus and
             Herrera-Levano, Julio Cesar},
  title   = {A Real-Time Embedded System for Driver Drowsiness Detection
             Based on Visual Analysis of the Eyes and Mouth Using
             Convolutional Neural Network and Mouth Aspect Ratio},
  journal = {Sensors},
  volume  = {24},
  number  = {19},
  pages   = {6261},
  year    = {2024},
  month   = sep,
  doi     = {10.3390/s24196261},
  url     = {https://doi.org/10.3390/s24196261}
}

@inproceedings{PetrellisEtAl2021,
  author    = {Petrellis, Nikos and Christakos, Panagiotis and
               Zogas, Stefanos and Mousouliotis, Panagiotis and
               Keramidas, Georgios and Voros, Nikolaos and
               Antonopoulos, Christos P.},
  title     = {Challenges Towards Hardware Acceleration of the
               Deformable Shape Tracking Application},
  booktitle = {Proceedings of the IEEE International Conference on
               Very Large Scale Integration},
  address   = {Virtual Conference, Singapore},
  year      = {2021},
  month     = oct,
  note      = {Conference held October 4--8, 2021}
}

@article{KumarEtAl2025,
  author  = {Kumar, A. and Kavipriya, G. and Amutha, S. and Dhanush, R.},
  title   = {Yawning Detection for Cognitive Distraction in Drivers
             Using {AlexNet}: A Deep Learning Approach},
  journal = {Procedia Computer Science},
  volume  = {252},
  pages   = {63--72},
  year    = {2025},
  doi     = {10.1016/j.procs.2024.12.007},
  url     = {https://doi.org/10.1016/j.procs.2024.12.007}
}

@article{RahmawatiEtAl2025,
  author  = {Rahmawati, Y. and Woraratpanya, K. and
             Ardiyanto, I. and Nugroho, H. A.},
  title   = {Evaluating the Effectiveness of Facial Action Features
             for the Early Detection of Driver Drowsiness in a
             Driving Safety Monitoring System},
  journal = {Communications in Science and Technology},
  volume  = {10},
  number  = {1},
  pages   = {179--189},
  year    = {2025},
  doi     = {10.21924/cst.10.1.2025.1594},
  url     = {https://doi.org/10.21924/cst.10.1.2025.1594}
}

@article{ZambranoEtAl2026,
  author  = {Zambrano, Tamia and Arias, Luis and Haro, Edgar and
             Santos, Victor and Trujillo-Guerrero, Mar{\'i}a},
  title   = {Driver Monitoring System Using Computer Vision for
             Real-Time Detection of Fatigue, Distraction and Emotion
             via Facial Landmarks and Deep Learning},
  journal = {Sensors},
  volume  = {26},
  number  = {3},
  pages   = {889},
  year    = {2026},
  month   = jan,
  doi     = {10.3390/s26030889},
  url     = {https://doi.org/10.3390/s26030889}
}

@inproceedings{jaegerTheechoStateapproachAnalysing2001,
  title = {The ''echo State'' Approach to Analysing and Training Recurrent Neural Networks},
  author = {Jaeger, Herbert},
  year = {2001},
  note = {GMD Report 148, German National Research Center for Information Technology}
}

@article{tanakaRecentAdvancesPhysical2019,
  title = {Recent Advances in Physical Reservoir Computing: A Review},
  author = {Tanaka, Gouhei and Yamane, Toshiyuki and H{\'e}roux, Jean Benoit and Nakane, Ryosho and Kanazawa, Naoki and Takeda, Seiji and Numata, Hidetoshi and Nakano, Daiju and Hirose, Akira},
  year = {2019},
  month = jul,
  journal = {Neural Networks},
  volume = {115},
  pages = {100--123},
  issn = {08936080},
  doi = {10.1016/j.neunet.2019.03.005}
}

@article{pathakUsingMachineLearning2017,
  title = {Using Machine Learning to Replicate Chaotic Attractors and Calculate {Lyapunov} Exponents from Data},
  author = {Pathak, Jaideep and Lu, Zhixin and Hunt, Brian R. and Girvan, Michelle and Ott, Edward},
  year = {2017},
  month = dec,
  journal = {Chaos: An Interdisciplinary Journal of Nonlinear Science},
  volume = {27},
  number = {12},
  pages = {121102},
  issn = {1054-1500},
  doi = {10.1063/1.5010300}
}

@article{domingoOptimalQuantumReservoir2022,
  title = {Optimal Quantum Reservoir Computing for the Noisy Intermediate-Scale Quantum Era},
  author = {Domingo, L. and Carlo, G. and Borondo, F.},
  year = {2022},
  month = oct,
  journal = {Physical Review E},
  volume = {106},
  number = {4},
  pages = {L043301},
  publisher = {American Physical Society},
  doi = {10.1103/PhysRevE.106.L043301}
}

@article{gauthierNextGenerationReservoir2021,
  title = {Next Generation Reservoir Computing},
  author = {Gauthier, Daniel J. and Bollt, Erik and Griffith, Aaron and Barbosa, Wendson A. S.},
  year = {2021},
  journal = {Nature Communications},
  volume = {12},
  number = {1},
  pages = {5564},
  doi = {10.1038/s41467-021-25801-2}
}

@article{bruckeBenchmarkingReservoirComputing2024,
  title = {Benchmarking Reservoir Computing for Residential Energy Demand Forecasting},
  author = {Brucke, Karoline and Schmitz, Simon and K{\"o}glmayr, Daniel and Baur, Sebastian and R{\"a}th, Christoph and Ansari, Esmail and Klement, Peter},
  year = {2024},
  month = jul,
  journal = {Energy and Buildings},
  volume = {314},
  pages = {114236},
  issn = {0378-7788},
  doi = {10.1016/j.enbuild.2024.114236}
}

@misc{TPE,
  title = {Tree-{{Structured Parzen Estimator}}: {{Understanding Its Algorithm Components}} and {{Their Roles}} for {{Better Empirical Performance}}},
  shorttitle = {Tree-{{Structured Parzen Estimator}}},
  author = {Watanabe, Shuhei},
  year = 2026,
  month = may,
  number = {arXiv:2304.11127},
  eprint = {2304.11127},
  primaryclass = {cs.LG},
  publisher = {arXiv},
  doi = {10.48550/arXiv.2304.11127},
}

@article{grattafiori2024llama3,
  title        = {The Llama 3 Herd of Models},
  author       = {Grattafiori, Aaron and others},
  journal      = {arXiv preprint arXiv:2407.21783},
  year         = {2024},
  doi          = {10.48550/arXiv.2407.21783},
  url          = {https://arxiv.org/abs/2407.21783}
}

@article{bai2025qwen25vl,
  title        = {Qwen2.5-VL Technical Report},
  author       = {Bai, Shuai and Chen, Keqin and Liu, Xuejing and Wang, Jialin
                  and Ge, Wenbin and Song, Sibo and Dang, Kai and Wang, Peng
                  and Wang, Shijie and Tang, Jun and others},
  journal      = {arXiv preprint arXiv:2502.13923},
  year         = {2025},
  doi          = {10.48550/arXiv.2502.13923},
  url          = {https://arxiv.org/abs/2502.13923}
}

@misc{yu2020hyperparameteroptimizationreviewalgorithms,
      title={Hyper-Parameter Optimization: A Review of Algorithms and Applications}, 
      author={Tong Yu and Hong Zhu},
      year={2020},
      eprint={2003.05689},
      archivePrefix={arXiv},
      primaryClass={cs.LG},
      url={https://arxiv.org/abs/2003.05689}, 
}

@inproceedings{NIPS2011_86e8f7ab,
 author = {Bergstra, James and Bardenet, R\'{e}mi and Bengio, Yoshua and K\'{e}gl, Bal\'{a}zs},
 booktitle = {Advances in Neural Information Processing Systems},
 editor = {J. Shawe-Taylor and R. Zemel and P. Bartlett and F. Pereira and K. Weinberger},
 publisher = {Curran Associates, Inc.},
 title = {Algorithms for Hyper-Parameter Optimization},
 url = {https://proceedings.neurips.cc/paper_files/paper/2011/file/86e8f7ab32cfd12577bc2619bc635690-Paper.pdf},
 volume = {24},
 year = {2011}
}

@article{YANG2020295,
title = {On hyperparameter optimization of machine learning algorithms: Theory and practice},
journal = {Neurocomputing},
volume = {415},
pages = {295-316},
year = {2020},
issn = {0925-2312},
doi = {https://doi.org/10.1016/j.neucom.2020.07.061},
url = {https://www.sciencedirect.com/science/article/pii/S0925231220311693},
author = {Li Yang and Abdallah Shami}
}

@Inbook{Feurer2019,
author="Feurer, Matthias
and Hutter, Frank",
editor="Hutter, Frank
and Kotthoff, Lars
and Vanschoren, Joaquin",
title="Hyperparameter Optimization",
bookTitle="Automated Machine Learning: Methods, Systems, Challenges",
year="2019",
publisher="Springer International Publishing",
address="Cham",
pages="3--33",
isbn="978-3-030-05318-5",
doi="10.1007/978-3-030-05318-5_1",
url="https://doi.org/10.1007/978-3-030-05318-5_1"
}

@article{2188385.2188395,
author = {Bergstra, James and Bengio, Yoshua},
title = {Random search for hyper-parameter optimization},
year = {2012},
issue_date = {3/1/2012},
publisher = {JMLR.org},
volume = {13},
number = {null},
issn = {1532-4435},
journal = {J. Mach. Learn. Res.},
month = feb,
pages = {281–305},
numpages = {25}
}

@InProceedings{10.1007/978-3-642-25566-3_40,
author="Hutter, Frank
and Hoos, Holger H.
and Leyton-Brown, Kevin",
editor="Coello, Carlos A. Coello",
title="Sequential Model-Based Optimization for General Algorithm Configuration",
booktitle="Learning and Intelligent Optimization",
year="2011",
publisher="Springer Berlin Heidelberg",
address="Berlin, Heidelberg",
pages="507--523",
isbn="978-3-642-25566-3"
}

@ARTICLE{7352306,
  author={Shahriari, Bobak and Swersky, Kevin and Wang, Ziyu and Adams, Ryan P. and de Freitas, Nando},
  journal={Proceedings of the IEEE}, 
  title={Taking the Human Out of the Loop: A Review of Bayesian Optimization}, 
  year={2016},
  volume={104},
  number={1},
  pages={148-175},
  doi={10.1109/JPROC.2015.2494218}}

@article{Preskill2018quantumcomputingin,
  doi = {10.22331/q-2018-08-06-79},
  url = {https://doi.org/10.22331/q-2018-08-06-79},
  title = {Quantum {C}omputing in the {NISQ} era and beyond},
  author = {Preskill, John},
  journal = {{Quantum}},
  issn = {2521-327X},
  publisher = {{Verein zur F{\"{o}}rderung des Open Access Publizierens in den Quantenwissenschaften}},
  volume = {2},
  pages = {79},
  month = aug,
  year = {2018}
}

@article{abbas2024challenges,
  title={Challenges and opportunities in quantum optimization},
  author={Abbas, Amira and Ambainis, Andris and Augustino, Brandon and B{\"a}rtschi, Andreas and Buhrman, Harry and Coffrin, Carleton and Cortiana, Giorgio and Dunjko, Vedran and Egger, Daniel J and Elmegreen, Bruce G and others},
  journal={Nature Reviews Physics},
  volume={6},
  number={12},
  pages={718--735},
  year={2024},
  publisher={Nature Publishing Group}
}

@article{baniata2024sok,
  title={SoK: Quantum computing methods for machine learning optimization},
  author={Baniata, Hamza},
  journal={Quantum Machine Intelligence},
  volume={6},
  number={2},
  pages={47},
  year={2024},
  publisher={Springer}
}

@article{sagingalieva2023hybrid,
  title={Hybrid quantum ResNet for car classification and its hyperparameter optimization},
  author={Sagingalieva, Asel and Kordzanganeh, Mo and Kurkin, Andrii and Melnikov, Artem and Kuhmistrov, Daniil and Perelshtein, Michael and Melnikov, Alexey and Skolik, Andrea and Dollen, David Von},
  journal={Quantum Machine Intelligence},
  volume={5},
  number={2},
  pages={38},
  year={2023},
  publisher={Springer}
}

@article{OSELEDETS201070,
title = {TT-cross approximation for multidimensional arrays},
journal = {Linear Algebra and its Applications},
volume = {432},
number = {1},
pages = {70-88},
year = {2010},
issn = {0024-3795},
doi = {https://doi.org/10.1016/j.laa.2009.07.024},
url = {https://www.sciencedirect.com/science/article/pii/S0024379509003747},
author = {Ivan Oseledets and Eugene Tyrtyshnikov}
}

@incollection{goreinov2010find,
  title={How to find a good submatrix},
  author={Goreinov, Sergei A and Oseledets, Ivan V and Savostyanov, Dimitry V and Tyrtyshnikov, Eugene E and Zamarashkin, Nikolay L},
  booktitle={Matrix Methods: Theory, Algorithms And Applications: Dedicated to the Memory of Gene Golub},
  pages={247--256},
  year={2010},
  publisher={World Scientific}
}

@article{RevModPhys.90.015002,
  title = {Adiabatic quantum computation},
  author = {Albash, Tameem and Lidar, Daniel A.},
  journal = {Rev. Mod. Phys.},
  volume = {90},
  issue = {1},
  pages = {015002},
  numpages = {64},
  year = {2018},
  month = {Jan},
  publisher = {American Physical Society},
  doi = {10.1103/RevModPhys.90.015002},
  url = {https://link.aps.org/doi/10.1103/RevModPhys.90.015002}
}

@article{doi:10.1137/080734479,
author = {Aharonov, Dorit and van Dam, Wim and Kempe, Julia and Landau, Zeph and Lloyd, Seth and Regev, Oded},
title = {Adiabatic Quantum Computation Is Equivalent to Standard Quantum Computation},
journal = {SIAM Review},
volume = {50},
number = {4},
pages = {755-787},
year = {2008},
doi = {10.1137/080734479}
}

@article{born1928beweis,
  title={Beweis des adiabatensatzes},
  author={Born, Max and Fock, Vladimir},
  journal={Zeitschrift f{\"u}r Physik},
  volume={51},
  number={3},
  pages={165--180},
  year={1928},
  publisher={Springer},
  doi={10.1007/BF01343193}
}

@article{Yarkoni_2022,
doi = {10.1088/1361-6633/ac8c54},
url = {https://doi.org/10.1088/1361-6633/ac8c54},
year = {2022},
month = {sep},
publisher = {IOP Publishing},
volume = {85},
number = {10},
pages = {104001},
author = {Yarkoni, Sheir and Raponi, Elena and Bäck, Thomas and Schmitt, Sebastian},
title = {Quantum annealing for industry applications: introduction and review},
journal = {Reports on Progress in Physics}
}

@article{FINNILA1994343,
title = {Quantum annealing: A new method for minimizing multidimensional functions},
journal = {Chemical Physics Letters},
volume = {219},
number = {5},
pages = {343-348},
year = {1994},
issn = {0009-2614},
doi = {https://doi.org/10.1016/0009-2614(94)00117-0},
url = {https://www.sciencedirect.com/science/article/pii/0009261494001170},
author = {A.B. Finnila and M.A. Gomez and C. Sebenik and C. Stenson and J.D. Doll}
}

@article{PhysRevE.58.5355,
  title = {Quantum annealing in the transverse Ising model},
  author = {Kadowaki, Tadashi and Nishimori, Hidetoshi},
  journal = {Phys. Rev. E},
  volume = {58},
  issue = {5},
  pages = {5355--5363},
  numpages = {0},
  year = {1998},
  month = {Nov},
  publisher = {American Physical Society},
  doi = {10.1103/PhysRevE.58.5355},
  url = {https://link.aps.org/doi/10.1103/PhysRevE.58.5355}
}

@article{Barahona_1982,
doi = {10.1088/0305-4470/15/10/028},
url = {https://doi.org/10.1088/0305-4470/15/10/028},
year = {1982},
volume = {15},
number = {10},
pages = {3241--3253},
author = {Barahona, Francisco},
title = {On the computational complexity of Ising spin glass models},
journal={Journal of Physics A: Mathematical and General},

}

@article{cipra2000ising,
  title={The Ising model is NP-complete},
  author={Cipra, Barry A},
  journal={Siam News},
  volume={33},
  number={6},
  pages={1--3},
  year={2000}
}

@article{kochenberger2014unconstrained,
  title={The unconstrained binary quadratic programming problem: a survey},
  author={Kochenberger, Gary and Hao, Jin-Kao and Glover, Fred and Lewis, Mark and L{\"u}, Zhipeng and Wang, Haibo and Wang, Yang},
  journal={Journal of combinatorial optimization},
  volume={28},
  number={1},
  pages={58--81},
  year={2014},
  publisher={Springer},
  doi={10.1007/s10878-014-9734-0}
}

@ARTICLE{10.3389/fphy.2014.00005,
AUTHOR={Lucas, Andrew },
TITLE={Ising formulations of many NP problems},
JOURNAL={Frontiers in Physics},
VOLUME={Volume 2 - 2014},
YEAR={2014},
URL={https://www.frontiersin.org/journals/physics/articles/10.3389/fphy.2014.00005},
DOI={10.3389/fphy.2014.00005},
ISSN={2296-424X},
}

@InProceedings{10.1007/978-3-031-57870-0_30,
author="Salloum, Hadi
and Aldaghstany, Hamza Shafee
and Orabi, Osama
and Haidar, Ahmad
and Bahrami, Mohammad Reza
and Mazzara, Manuel",
editor="Barolli, Leonard",
title="Integration of Machine Learning with Quantum Annealing",
booktitle="Advanced Information Networking and Applications",
year="2024",
publisher="Springer Nature Switzerland",
address="Cham",
pages="338--348",
doi="10.1007/978-3-031-57870-0_30"
}

@misc{li2018hyperbandnovelbanditbasedapproach,
      title={Hyperband: A Novel Bandit-Based Approach to Hyperparameter Optimization}, 
      author={Lisha Li and Kevin Jamieson and Giulia DeSalvo and Afshin Rostamizadeh and Ameet Talwalkar},
      year={2018},
      eprint={1603.06560},
      archivePrefix={arXiv},
      primaryClass={cs.LG},
      url={https://arxiv.org/abs/1603.06560}, 
}

@misc{li2020massivelyparallelhyperparametertuning,
      title={A System for Massively Parallel Hyperparameter Tuning}, 
      author={Liam Li and Kevin Jamieson and Afshin Rostamizadeh and Ekaterina Gonina and Moritz Hardt and Benjamin Recht and Ameet Talwalkar},
      year={2020},
      eprint={1810.05934},
      archivePrefix={arXiv},
      primaryClass={cs.LG},
      url={https://arxiv.org/abs/1810.05934}, 
}

@article{ Amboage2024,
	author = {{García Amboage, Juan Pablo} and {Wulff, Eric} and {Girone, Maria} and {Pena, Tomás F.}},
	title = {Model Performance Prediction for Hyperparameter Optimization of Deep Learning Models Using High Performance Computing and Quantum Annealing},
	DOI= "10.1051/epjconf/202429512005",
	url= "https://doi.org/10.1051/epjconf/202429512005",
	journal = {EPJ Web of Conf.},
	year = 2024,
	volume = 295,
	pages = "12005",
}

@article{wulff2024distributed,
  title={Distributed hybrid quantum-classical performance prediction for hyperparameter optimization},
  author={Wulff, Eric and Garcia Amboage, Juan Pablo and Aach, Marcel and Gislason, Thorsteinn Eli and Ingolfsson, Thorsteinn Kristinn and Ingolfsson, Tomas Kristinn and Pasetto, Edoardo and Delilbasic, Amer and Riedel, Morris and Sarma, Rakesh and others},
  journal={Quantum machine intelligence},
  volume={6},
  number={2},
  pages={59},
  year={2024},
  publisher={Springer},
  doi={10.1007/s42484-024-00198-5}
}

@misc{wulff2023hyperparameteroptimizationquantumassistedmodel,
      title={Hyperparameter optimization, quantum-assisted model performance prediction, and benchmarking of AI-based High Energy Physics workloads using HPC}, 
      author={Eric Wulff and Maria Girone and David Southwick and Juan Pablo García Amboage and Eduard Cuba},
      year={2023},
      eprint={2303.15053},
      archivePrefix={arXiv},
      primaryClass={physics.data-an},
      url={https://arxiv.org/abs/2303.15053}, 
}

@article{doi:10.1137/S0097539795293172,
author = {Shor, Peter W.},
title = {Polynomial-Time Algorithms for Prime Factorization and Discrete Logarithms on a Quantum Computer},
journal = {SIAM Journal on Computing},
volume = {26},
number = {5},
pages = {1484-1509},
year = {1997},
doi = {10.1137/S0097539795293172},
URL = {https://doi.org/10.1137/S0097539795293172},
eprint = {https://doi.org/10.1137/S0097539795293172}
}

@article{PhysRevLett.103.150502,
  title = {Quantum Algorithm for Linear Systems of Equations},
  author = {Harrow, Aram W. and Hassidim, Avinatan and Lloyd, Seth},
  journal = {Phys. Rev. Lett.},
  volume = {103},
  issue = {15},
  pages = {150502},
  numpages = {4},
  year = {2009},
  month = {Oct},
  publisher = {American Physical Society},
  doi = {10.1103/PhysRevLett.103.150502},
  url = {https://link.aps.org/doi/10.1103/PhysRevLett.103.150502}
}

@article{cerezo2021variational,
  title={Variational quantum algorithms},
  author={Cerezo, Marco and Arrasmith, Andrew and Babbush, Ryan and Benjamin, Simon C and Endo, Suguru and Fujii, Keisuke and McClean, Jarrod R and Mitarai, Kosuke and Yuan, Xiao and Cincio, Lukasz and others},
  journal={Nature Reviews Physics},
  volume={3},
  number={9},
  pages={625--644},
  year={2021},
  publisher={Nature Publishing Group UK London},
  doi={10.1038/s42254-021-00348-9}
}

@article{peruzzo2014variational,
  title={A variational eigenvalue solver on a photonic quantum processor},
  author={Peruzzo, Alberto and McClean, Jarrod and Shadbolt, Peter and Yung, Man-Hong and Zhou, Xiao-Qi and Love, Peter J and Aspuru-Guzik, Al{\'a}n and O’brien, Jeremy L},
  journal={Nature communications},
  volume={5},
  number={1},
  pages={4213},
  year={2014},
  publisher={Nature Publishing Group UK London},
  doi={10.1038/ncomms5213}
}

@misc{farhi2014quantumapproximateoptimizationalgorithm,
      title={A Quantum Approximate Optimization Algorithm}, 
      author={Edward Farhi and Jeffrey Goldstone and Sam Gutmann},
      year={2014},
      eprint={1411.4028},
      archivePrefix={arXiv},
      primaryClass={quant-ph},
      url={https://arxiv.org/abs/1411.4028}, 
}

@article{TILLY20221,
title = {The Variational Quantum Eigensolver: A review of methods and best practices},
journal = {Physics Reports},
volume = {986},
pages = {1-128},
year = {2022},
note = {The Variational Quantum Eigensolver: a review of methods and best practices},
issn = {0370-1573},
doi = {https://doi.org/10.1016/j.physrep.2022.08.003},
url = {https://www.sciencedirect.com/science/article/pii/S0370157322003118},
author = {Jules Tilly and Hongxiang Chen and Shuxiang Cao and Dario Picozzi and Kanav Setia and Ying Li and Edward Grant and Leonard Wossnig and Ivan Rungger and George H. Booth and Jonathan Tennyson}
}

@misc{consulpacareu2023,
      title={Quantum Machine Learning hyperparameter search}, 
      author={S. Consul-Pacareu and R. Montaño and Kevin Rodriguez-Fernandez and Àlex Corretgé and Esteve Vilella-Moreno and Daniel Casado-Faulí and Parfait Atchade-Adelomou},
      year={2023},
      eprint={2302.10298},
      archivePrefix={arXiv},
      primaryClass={cs.LG},
      url={https://arxiv.org/abs/2302.10298}, 
}

@article{PhysRevA.103.032430,
  title = {Effect of data encoding on the expressive power of variational quantum-machine-learning models},
  author = {Schuld, Maria and Sweke, Ryan and Meyer, Johannes Jakob},
  journal = {Phys. Rev. A},
  volume = {103},
  issue = {3},
  pages = {032430},
  numpages = {12},
  year = {2021},
  month = {Mar},
  publisher = {American Physical Society},
  doi = {10.1103/PhysRevA.103.032430},
  url = {https://link.aps.org/doi/10.1103/PhysRevA.103.032430}
}

@article{mcclean2018barren,
  title={Barren plateaus in quantum neural network training landscapes},
  author={McClean, Jarrod R and Boixo, Sergio and Smelyanskiy, Vadim N and Babbush, Ryan and Neven, Hartmut},
  journal={Nature communications},
  volume={9},
  number={1},
  pages={4812},
  year={2018},
  publisher={Nature Publishing Group UK London},
  doi={10.1038/s41467-018-07090-4}
}

@article{larocca2025barren,
  title={Barren plateaus in variational quantum computing},
  author={Larocca, Martin and Thanasilp, Supanut and Wang, Samson and Sharma, Kunal and Biamonte, Jacob and Coles, Patrick J and Cincio, Lukasz and McClean, Jarrod R and Holmes, Zo{\"e} and Cerezo, Marco},
  journal={Nature Reviews Physics},
  volume={7},
  number={4},
  pages={174--189},
  year={2025},
  publisher={Nature Publishing Group UK London},
  doi={10.1038/s42254-025-00813-9}
}

@article{cerezo2025does,
  title={Does provable absence of barren plateaus imply classical simulability?},
  author={Cerezo, Marco and Larocca, Martin and Garc{\'\i}a-Mart{\'\i}n, Diego and Diaz, Nelson L and Braccia, Paolo and Fontana, Enrico and Rudolph, Manuel S and Bermejo, Pablo and Ijaz, Aroosa and Thanasilp, Supanut and others},
  journal={Nature Communications},
  volume={16},
  number={1},
  pages={7907},
  year={2025},
  publisher={Nature Publishing Group UK London},
  doi={10.1038/s41467-025-63099-6}
}

@INPROCEEDINGS{10821353,
  author={Herbst, Sabrina and De Maio, Vincenzo and Brandic, Ivona},
  booktitle={2024 IEEE International Conference on Quantum Computing and Engineering (QCE)}, 
  title={On Optimizing Hyperparameters for Quantum Neural Networks}, 
  year={2024},
  volume={01},
  number={},
  pages={1478-1489},
  doi={10.1109/QCE60285.2024.00174}
}

@misc{grover1996fast,
      title={A fast quantum mechanical algorithm for database search}, 
      author={Lov K. Grover},
      year={1996},
      eprint={quant-ph/9605043},
      archivePrefix={arXiv},
      primaryClass={quant-ph},
      url={https://arxiv.org/abs/quant-ph/9605043}, 
}

@article{doi:10.1137/040605072,
author = {Baritompa, W. P. and Bulger, D. W. and Wood, G. R.},
title = {Grover's Quantum Algorithm Applied to Global Optimization},
journal = {SIAM Journal on Optimization},
volume = {15},
number = {4},
pages = {1170-1184},
year = {2005},
doi = {10.1137/040605072},
URL = {https://doi.org/10.1137/040605072}
}

@misc{jura2025,
      title={Quantum-Enhanced Weight Optimization for Neural Networks Using Grover's Algorithm}, 
      author={Stefan-Alexandru Jura and Mihai Udrescu},
      year={2025},
      eprint={2504.14568},
      archivePrefix={arXiv},
      primaryClass={quant-ph},
      url={https://arxiv.org/abs/2504.14568}, 
}

@INPROCEEDINGS{8923910,
  author={de Souza, Luciano S. and de Carvalho, Jonathan H.A. and Ferreira, Tiago A.E.},
  booktitle={2019 8th Brazilian Conference on Intelligent Systems (BRACIS)}, 
  title={Quantum Walk to Train a Classical Artificial Neural Network}, 
  year={2019},
  volume={},
  number={},
  pages={836-841},
  doi={10.1109/BRACIS.2019.00149}
}

@article{orus2019tensor,
  title={Tensor networks for complex quantum systems},
  author={Or{\'u}s, Rom{\'a}n},
  journal={Nature Reviews Physics},
  volume={1},
  number={9},
  pages={538--550},
  year={2019},
  publisher={Nature Publishing Group UK London},
  doi={10.1038/s42254-019-0086-7}
}

@misc{biamonte2020,
      title={Lectures on Quantum Tensor Networks}, 
      author={Jacob Biamonte},
      year={2020},
      eprint={1912.10049},
      archivePrefix={arXiv},
      primaryClass={quant-ph},
      url={https://arxiv.org/abs/1912.10049}, 
}

@article{RevModPhys.82.277,
  title = {Colloquium: Area laws for the entanglement entropy},
  author = {Eisert, J. and Cramer, M. and Plenio, M. B.},
  journal = {Rev. Mod. Phys.},
  volume = {82},
  issue = {1},
  pages = {277--306},
  numpages = {0},
  year = {2010},
  month = {Feb},
  publisher = {American Physical Society},
  doi = {10.1103/RevModPhys.82.277},
  url = {https://link.aps.org/doi/10.1103/RevModPhys.82.277}
}

@article{PhysRevLett.91.147902,
  title = {Efficient Classical Simulation of Slightly Entangled Quantum Computations},
  author = {Vidal, Guifr{\'e}},
  journal = {Phys. Rev. Lett.},
  volume = {91},
  issue = {14},
  pages = {147902},
  numpages = {4},
  year = {2003},
  month = {Oct},
  publisher = {American Physical Society},
  doi = {10.1103/PhysRevLett.91.147902},
  url = {https://link.aps.org/doi/10.1103/PhysRevLett.91.147902}
}

@article{doi:10.1137/090752286,
author = {Oseledets, I. V.},
title = {Tensor-Train Decomposition},
journal = {SIAM Journal on Scientific Computing},
volume = {33},
number = {5},
pages = {2295-2317},
year = {2011},
doi = {10.1137/090752286},
URL = {https://doi.org/10.1137/090752286},
eprint = {https://doi.org/10.1137/090752286}
}

@misc{verstraete2004,
      title={Renormalization algorithms for Quantum-Many Body Systems in two and higher dimensions}, 
      author={F. Verstraete and J. I. Cirac},
      year={2004},
      eprint={cond-mat/0407066},
      archivePrefix={arXiv},
      primaryClass={cond-mat.str-el},
      url={https://arxiv.org/abs/cond-mat/0407066}, 
}

@article{PhysRevLett.99.220405,
  title = {Entanglement Renormalization},
  author = {Vidal, G.},
  journal = {Phys. Rev. Lett.},
  volume = {99},
  issue = {22},
  pages = {220405},
  numpages = {4},
  year = {2007},
  month = {Nov},
  publisher = {American Physical Society},
  doi = {10.1103/PhysRevLett.99.220405},
  url = {https://link.aps.org/doi/10.1103/PhysRevLett.99.220405}
}

@misc{sozykin2022ttopt,
      title={TTOpt: A Maximum Volume Quantized Tensor Train-based Optimization and its Application to Reinforcement Learning}, 
      author={Konstantin Sozykin and Andrei Chertkov and Roman Schutski and Anh-Huy Phan and Andrzej Cichocki and Ivan Oseledets},
      year={2022},
      eprint={2205.00293},
      archivePrefix={arXiv},
      primaryClass={cs.LG},
      url={https://arxiv.org/abs/2205.00293}, 
}

@Article{app15041852,
AUTHOR = {Naumov, A. and Melnikov, A. and Perelshtein, M. and Melnikov, Ar. and Abronin, V. and Oksanichenko, F.},
TITLE = {Tensor Network Methods for Hyperparameter Optimization and Compression of Convolutional Neural Networks},
JOURNAL = {Applied Sciences},
VOLUME = {15},
YEAR = {2025},
NUMBER = {4},
ARTICLE-NUMBER = {1852},
URL = {https://www.mdpi.com/2076-3417/15/4/1852},
ISSN = {2076-3417},
DOI = {10.3390/app15041852}
}

@misc{batsheva2023protes,
      title={PROTES: Probabilistic Optimization with Tensor Sampling}, 
      author={Anastasia Batsheva and Andrei Chertkov and Gleb Ryzhakov and Ivan Oseledets},
      year={2023},
      eprint={2301.12162},
      archivePrefix={arXiv},
      primaryClass={math.NA},
      url={https://arxiv.org/abs/2301.12162}, 
}

@misc{chertkov2022,
      title={Optimization of Functions Given in the Tensor Train Format}, 
      author={Andrei Chertkov and Gleb Ryzhakov and Georgii Novikov and Ivan Oseledets},
      year={2022},
      eprint={2209.14808},
      archivePrefix={arXiv},
      primaryClass={math.NA},
      url={https://arxiv.org/abs/2209.14808}, 
}

@article{doi:10.1177/02783649231217527,
author = {Suhan Shetty and Teguh Lembono and Tobias Löw and Sylvain Calinon},
title ={Tensor train for global optimization problems in robotics},
journal = {The International Journal of Robotics Research},
volume = {43},
number = {6},
pages = {811-839},
year = {2024},
doi = {10.1177/02783649231217527},
URL = {https://doi.org/10.1177/02783649231217527},
eprint = {https://doi.org/10.1177/02783649231217527}
}

@ARTICLE{9762916,
  author={Selvanayagam, Cheryl and Duong, Pham Luu Trung and Wilkerson, Brett and Raghavan, Nagarajan},
  journal={IEEE Access}, 
  title={Global Optimization of Surface Warpage for Inverse Design of Ultra-Thin Electronic Packages Using Tensor Train Decomposition}, 
  year={2022},
  volume={10},
  number={},
  pages={48589-48602},
  doi={10.1109/ACCESS.2022.3170455}}

@article{10.1021/acs.jctc.1c00292,
    author = {Soley, Micheline
B. and Bergold, Paul and Batista, Victor S.},
    title = {Iterative Power Algorithm for Global Optimization
with Quantics Tensor Trains},
    journal = {Journal of Chemical Theory and Computation},
    volume = {17},
    number = {6},
    pages = {3280-3291},
    year = {2021},
    issn = {1549-9618},
    doi = {10.1021/acs.jctc.1c00292},
    url = {https://doi.org/10.1021/acs.jctc.1c00292},
    eprint = {https://pubs.acs.org/jctcce/article-pdf/17/6/3280/8283687/ct1c00292.pdf},
}

@misc{eggensperger2022,
      title={HPOBench: A Collection of Reproducible Multi-Fidelity Benchmark Problems for HPO}, 
      author={Katharina Eggensperger and Philipp Müller and Neeratyoy Mallik and Matthias Feurer and René Sass and Aaron Klein and Noor Awad and Marius Lindauer and Frank Hutter},
      year={2022},
      eprint={2109.06716},
      archivePrefix={arXiv},
      primaryClass={cs.LG},
      url={https://arxiv.org/abs/2109.06716}, 
}

@inproceedings{abtahi2014yawdd,
    author    = {Abtahi, Shabnam and Omidyeganeh, Mohammad and Shirmohammadi, Shervin and Hariri, Behnoosh},
    title     = {{YawDD}: A Yawning Detection Dataset},
    booktitle = {Proceedings of the ACM Multimedia Systems Conference},
    address   = {Singapore},
    pages     = {24--28},
    year      = {2014},
    month     = mar,
    doi       = {10.1145/2557642.2563678}
}

@article{JLS21,
  title={Pixel-in-Pixel Net: Towards Efficient Facial Landmark Detection in the Wild},
  author={Haibo Jin and Shengcai Liao and Ling Shao},
  journal={International Journal of Computer Vision},
  publisher={Springer Science and Business Media LLC},
  ISSN={1573-1405},
  url={http://dx.doi.org/10.1007/s11263-021-01521-4},
  DOI={10.1007/s11263-021-01521-4},
  year={2021},
  month={Sep}
}

@article{hochreiter1997long,
  author  = {Hochreiter, Sepp and Schmidhuber, J{\"u}rgen},
  title   = {Long Short-Term Memory},
  journal = {Neural Computation},
  volume  = {9},
  number  = {8},
  pages   = {1735--1780},
  year    = {1997},
  doi     = {10.1162/neco.1997.9.8.1735}
}

@article{VINOTHA2026200431,
title = {Quantum inspired hyperparameter optimization for enhanced deep learning based intrusion detection in wireless sensor networks},
journal = {Systems and Soft Computing},
volume = {8},
pages = {200431},
year = {2026},
issn = {2772-9419},
doi = {https://doi.org/10.1016/j.sasc.2025.200431},
author = {K. Vinotha and P. Eswaran}
}

@article{MIKHALEV2018187,
title = {Rectangular maximum-volume submatrices and their applications},
journal = {Linear Algebra and its Applications},
volume = {538},
pages = {187-211},
year = {2018},
issn = {0024-3795},
doi = {https://doi.org/10.1016/j.laa.2017.10.014},
url = {https://www.sciencedirect.com/science/article/pii/S0024379517305931},
author = {A. Mikhalev and I.V. Oseledets},
}

@inproceedings{optuna_2019,
	title={Optuna: A Next-generation Hyperparameter Optimization Framework},
	author={Akiba, Takuya and Sano, Shotaro and Yanase, Toshihiko and Ohta, Takeru and Koyama, Masanori},
	booktitle={Proceedings of the 25th {ACM} {SIGKDD} International Conference on Knowledge Discovery and Data Mining},
    pages= {2623-2631},
	year={2019}
}

@misc{garcíamolina2026seemps,
      title={SeeMPS: A Python-based Matrix Product State and Tensor Train Library}, 
      author={Paula García-Molina and Juan José Rodríguez-Aldavero and Jorge Gidi and Juan José García-Ripoll},
      year={2026},
      eprint={2601.16734},
      archivePrefix={arXiv},
      primaryClass={quant-ph},
      url={https://arxiv.org/abs/2601.16734}, 
}

\end{document}